\documentclass[sigconf,nonacm]{acmart}
\usepackage{xspace}              

\usepackage{mathtools}           
\usepackage{amsfonts}            
\usepackage{pifont}              
\usepackage[ruled,vlined,linesnumbered]{algorithm2e} 
\SetKwInput{KwIn}{Require}
\SetKwInput{KwOut}{Ensure}
\SetKwComment{Comment}{$\triangleright$\ }{}

\usepackage{amssymb}             

\usepackage{amsthm}              

\usepackage{multirow}            
\usepackage{colortbl}            
\usepackage[skins,breakable]{tcolorbox} 

\definecolor{nicegreen}{HTML}{009900}
\definecolor{nicered}{HTML}{CC0000}
\definecolor{oursbg}{HTML}{F2F9FF}

\usepackage[shortlabels]{enumitem} 
\setenumerate[1]{itemsep=0pt,partopsep=0pt,parsep=\parskip,topsep=0.5pt}
\setitemize[1]{itemsep=0pt,partopsep=0pt,parsep=\parskip,topsep=0.5pt}
\setdescription{itemsep=0pt,partopsep=0pt,parsep=\parskip,topsep=0.5pt}

\usepackage[capitalize,noabbrev]{cleveref} 

\newtheorem{definition}{\bf Definition}

\newtheorem{example}{\bf Example}
\newtheorem*{theorem*}{\bf Research Problem}

\newcommand{\method}{\textsc{Atom}\xspace}
\newcommand{\FRAG}{\textsc{Frag}\xspace}
\newcommand{\MMM}{\textsc{M3DocRag}\xspace}
\newcommand{\MDoc}{\textsc{MDocAgent}\xspace}
\newcommand{\SimpleDoc}{\textsc{SimpleDoc}\xspace}
\newcommand{\SLEUTH}{\textsc{Sleuth}\xspace}
\newcommand{\FullDoc}{\textsc{FullDoc}\xspace}
\newcommand{\ZeroShot}{\textsc{ZeroShot}\xspace}
\newcommand{\Oracle}{\textsc{Oracle}\xspace}

\newtcolorbox{promptbox}[2][]{
  colback=gray!5!white,
  colframe=gray!75!black,
  title={#2},
  fonttitle=\bfseries,
  breakable,
  enhanced,
  boxrule=0.8pt,
  sharp corners,
  #1
}

\AtBeginDocument{%
  }

\copyrightyear{2027}
\acmYear{2027}
\setcopyright{cc}
\setcctype{by}

\acmConference[KDD 2027]{Proceedings of the 33rd ACM SIGKDD Conference on Knowledge Discovery and Data Mining V.1}{August 1--5, 2027}{San Jose, CA, USA.}

\acmBooktitle{Proceedings of the 33rd ACM SIGKDD Conference on Knowledge Discovery and Data Mining V.1 (KDD 2027), August 1--5, 2027, San Jose, CA, USA}

\acmISBN{979-8-4007-3134-1/2027/08}
\acmDOI{10.1145/XXXXXXX.XXXXXXX}

\begin{document}
\title{Retrieve, Read, or Reason? Dynamic Action Trajectory Optimization for Multimodal Document Understanding}

\author{Jiajun Pan}
\authornote{Also with Hangzhou High-Tech Zone (Binjiang) Institute of Blockchain and Data Security, Hangzhou, China.}
\orcid{0009-0006-9562-0262}
\affiliation{%
  \department{The State Key Laboratory of Blockchain and Data Security}
  \institution{Zhejiang University}
  \city{Hangzhou}
  \country{China}
}
\email{panjiaj@zju.edu.cn}

\author{Qi Zhu}
\orcid{0000-0003-0129-8542}
\affiliation{%
  \department{The State Key Laboratory of Blockchain and Data Security}
  \institution{Zhejiang University}
  \city{Hangzhou}
  \country{China}
}
\email{qi.zhu.ckc@gmail.com}

\author{Xiaoling Gu}
\orcid{0000-0002-2876-1771}
\affiliation{%
  \institution{Hangzhou Dianzi University}
  \city{Hangzhou}
  \country{China}
}
\email{guxl@hdu.edu.cn}

\author{Jinpeng Chen}
\orcid{0000-0003-4157-5110}
\affiliation{%
  \department{School of Computer Science (National Pilot Software Engineering School)}
  \institution{Beijing University of Posts and Telecommunications}
  \city{Beijing}
  \country{China}
}
\email{jpchen@bupt.edu.cn}

\author{Haobo Wang}
\authornotemark[1]
\orcid{0000-0001-8586-3048}
\affiliation{%
  \department{The State Key Laboratory of Blockchain and Data Security}
  \institution{Zhejiang University}
  \city{Hangzhou}
  \country{China}
}
\email{wanghaobo@zju.edu.cn}

\author{Binhui Yao}
\orcid{0000-0002-1998-8640}
\affiliation{%
  \department{College of Computer Science and Technology}
  \institution{Zhejiang University}
  \city{Hangzhou}
  \country{China}
}
\email{12321292@zju.edu.cn}

\author{Huan Li}
\authornotemark[1]
\authornote{Corresponding author.}
\orcid{0000-0003-0084-1662}
\affiliation{%
  \department{The State Key Laboratory of Blockchain and Data Security}
  \institution{Zhejiang University}
  \city{Hangzhou}
  \country{China}
}
\email{lihuan.cs@zju.edu.cn}

\renewcommand{\shortauthors}{Jiajun Pan et al.}

\begin{abstract}
Multimodal Document Understanding (MDU) requires grounding answers in documents spanning hundreds of pages with dense text and complex layouts. Current approaches, ranging from one-shot retrieval to iterative RAG, struggle to navigate this massive information space, often falling into a \emph{Paradox of Path Length}: extending cross-modal reasoning chains to bridge semantic gaps leads to information dispersion and the propagation of local retrieval failures. 
To address this, we propose \method{}, a training-free framework for inference-time trajectory planning that reformulates MDU as an \emph{action trajectory optimization} problem.
To tackle information dispersion, \method{} introduces three \emph{Memory-Centric Atomic Actions} (\texttt{Retrieve}, \texttt{Read}, \texttt{Reason}) that crystallize scattered evidence into a persistent unified memory. 
To mitigate propagated misguidance, we design a \emph{Visual-Semantic Lookahead Planner} (VSLP). By simulating future steps in a latent belief space, VSLP evaluates intermediate actions via a hybrid value function, allowing the agent to prioritize promising trajectories and reduce further investment in low-value continuations.
Extensive experiments on four benchmarks show that \method{} attains the best average accuracy under both tested backbones. Notably, average gains across the tested backbones (+3.81\% on \texttt{GLM} and +3.62\% on \texttt{Qwen}) indicate broad effectiveness across these backbones.
The code is available at \url{https://github.com/SuDIS-ZJU/ATOM}.

\end{abstract}



\maketitle

\section{Introduction}
\label{sec:intro}

\begin{figure}
  \centering
  \includegraphics[width=0.95\linewidth]{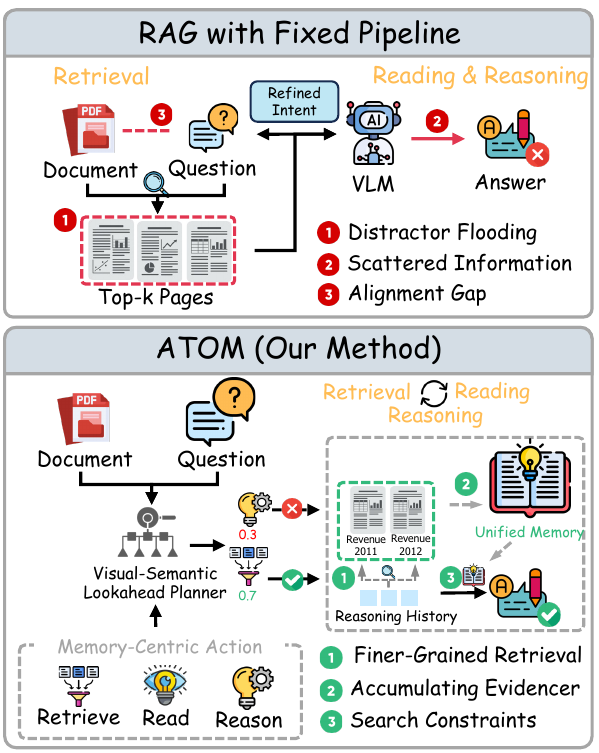}
  \Description{Framework comparison: (a) Conventional RAG with fixed pipeline. (b) The proposed ATOM performs visual-semantic lookahead over memory-grounded actions.}
  \caption{Framework comparison: (a) Conventional RAG with fixed pipeline. (b) The proposed \method{} performs visual-semantic lookahead over memory-grounded actions.}
  \label{fig:comparision}
\end{figure}

Multimodal Document Understanding (MDU) serves as the bedrock for automating knowledge-intensive tasks in professional domains, from identifying trends in long-form financial reports to extracting specific technical specifications from complex user manuals.
Unlike general visual question answering, MDU requires grounding answers in documents that typically span hundreds of pages, containing dense text interleaved with complex charts and layouts~\cite{ma2024mmlongbench, deng2025longdocurl}. The core challenge lies not merely in reasoning over visual information, but in how to locate the required evidence in this massive information space.

To tackle this, early research adopted a static RAG (one-shot retrieval)~\cite{huang2025frag, cho2024m3docrag}. Building on the ``Page-as-Image'' retrieval technique~\cite{faysse2024colpali}, these methods fetch the top-$k$ most semantically similar pages and feed them into a Visual Language Model (VLM). While effective for simple lookups, this approach falters when the query is complex or multi-hop, leading the one-shot retrieval to fail in capturing the full evidence chain.
Recognizing this, the field has shifted toward \textbf{\emph{iterative RAG}}~\cite{han2025mdocagent, jain2025simpledoc}, where agents execute retrieval and generation in a loop, aiming to progressively refine the context.
However, as shown in~\cref{fig:comparision}, the evaluated one-shot and iterative systems follow a single execution trajectory without explicitly comparing branched future action sequences. This limitation motivates our study of three recurring failure modes.
\begin{example}\label{example:issues}
Given the query: ``\textit{Which mobile phone brand had the highest revenue between 2011 and 2015 in this market?}'', first, a multi-modal retriever likely fetches semantically similar but uninformative pages, such as paragraphs analyzing a best-selling product in a single year (\underline{\textbf{I1} \textsf{Distractor Flooding}}).
Second, correctly interpreting the evidence requires synthesizing cross-modal elements: e.g., aligning a revenue pie chart with a textual footnote specifying the unit as ``10M USD'' (\underline{\textbf{I2} \textsf{Scattered Information}}).
Last but not least, direct retrieval fails because documents rarely state the final answer explicitly; instead requiring the aggregation of multiple evidences (e.g., sales data across years) (\underline{\textbf{I3} \textsf{Alignment Gap}}).
\end{example}
Together, these issues expose a fundamental tension in complex MDU: bridging the \emph{Alignment Gap} (I3) requires a longer retrieval--reasoning chain, yet extending that chain makes \emph{Scattered Information} (I2) harder to preserve and gives \emph{Distractor Flooding} (I1) more opportunities to bias later decisions. We call this tension the \emph{Paradox of Path Length}, which creates two practical challenges:

\begin{enumerate}[leftmargin=*]
    \item \textbf{C1: Information Dispersion in Elongated Chains}. 
    As the agent transforms a high-level question into successive retrieval targets to bridge (\textbf{I3} \textsf{Alignment Gap}), the evidence required by (\textbf{I2} \textsf{Scattered Information}) accumulates across distant pages and modalities. When this evidence survives only as unstructured reasoning history, relevant facts can be forgotten, mixed with intermediate hypotheses.

    \item \textbf{C2: Propagated Misguidance from Local Failure}. 
    Because every follow-up action is conditioned on the current state, (\textbf{I1} \textsf{Distractors}) can bias query reformulation and compound over subsequent steps. A single-trajectory agent has no alternative evidence state against which to compare or recover from such locally plausible but globally misleading decisions.
\end{enumerate}

To resolve these challenges, we argue that complex MDU demands a shift from static retrieval pipelines to dynamic inference-time compute. We propose \method{} (\textbf{A}ction \textbf{T}rajectory \textbf{O}ptimization for \textbf{M}DU), a training-free MDU framework for memory-grounded inference-time trajectory planning that addresses these failure modes through two tightly coupled designs. Its central principle is to organize each candidate trajectory around an explicit, branch-local Unified Memory, turning partial multimodal observations into grounded and comparable reasoning states.


As shown in \cref{fig:comparision}(b), to tackle Information Dispersion (C1), we redesign the interaction paradigm around a set of \emph{Memory-Centric Atomic Actions}.
Whereas a free-form reasoning history implicitly mixes observations and intermediate hypotheses, \method{} externalizes the evidence accumulated along each branch into a persistent Unified Memory.
Specifically, our \texttt{Retrieve} action decomposes high-level intent into fine-grained sub-queries to fetch precise evidence;
the \texttt{Read} action writes the retrieved visual data into structured items within the memory;
and the \texttt{Reason} action synthesizes the accumulated memory to identify missing evidence and formulate the next retrieval intent.
The Unified Memory is therefore not a passive transcript, but the explicit interface connecting evidence acquisition, action selection, and answer verification.
This cycle is designed to accumulate scattered evidence into a coherent state, reduce attention dispersion across reasoning steps, and make partial trajectories comparable.

To mitigate Propagated Misguidance (C2), we introduce the \emph{Visual-Semantic Lookahead Planner} (VSLP).
Built on these memory-grounded states, VSLP explores alternative action continuations and estimates their utility using a hybrid evidence-based reward.
Linear pipelines are prone to ``blind commitment,'' where a single local error (e.g., retrieving a misleading chart) irreversibly corrupts the subsequent reasoning. VSLP addresses this limitation by introducing a \textbf{\emph{Lookahead}} mechanism.
Under a finite inference budget, VSLP uses trajectory-level value estimates to prioritize promising evidence paths and reduce further investment in low-reward continuations.
By evaluating sampled trajectories grounded in explicit memory states, VSLP can reduce error propagation. The structured memory makes partial trajectories comparable and thereby makes lookahead meaningful.

We evaluate \method{} on four challenging MDU benchmarks.
Across the two tested backbones, \method{} achieves the best average accuracy among strong one-shot and iterative baselines.
Notably, the average improvements across the evaluated backbones ({+3.81\%} on \texttt{GLM} and {+3.62\%} on \texttt{Qwen}) support effectiveness across the tested backbones while reflecting dataset-dependent variance.
In summary, our contributions are:
\begin{itemize}[leftmargin=*]
\item We formulate MDU as a dynamic action trajectory optimization problem, providing a task-specific objective for applying search-based inference in multimodal contexts (\cref{sec:problem}).
\item We propose a training-free framework \method{} that combines a dual-layer Unified Memory and MDU-specific atomic actions with a Visual-Semantic Lookahead Planner to navigate a latent belief space and optimize action trajectories (\cref{sec:method}).
\item We demonstrate through extensive experiments that \method{} improves average accuracy under noisy long-document evidence chains across multiple benchmarks and backbones (\cref{sec:experiments}).
\end{itemize}


\section{Related Work}
\label{sec:related}

\noindent\textbf{Multimodal Document Understanding}.
Multimodal Document Understanding (MDU) aims to answer questions grounded in documents that typically contain dense text, complex layouts, and diverse visual objects such as charts and figures~\cite{mathew2021docvqa, ding2022v, masry2022chartqa, tanaka2023slidevqa}.
Concurrently, it has evolved from low-level perception to high-level reasoning. Early works treated documents as static images, relying on cascaded OCR pipelines~\cite{mathew2021docvqa, xu2020layoutlm} or captioning modules~\cite{obeid2020chart, hsu2021scicap} to serialize visual content into text. While effective for single-page extraction, these methods sever the connection between layout and semantics. The advent of Multimodal Large Language Models (MLLMs) shifted the paradigm toward end-to-end reasoning, where models directly process visual tokens to interpret complex layouts and charts~\cite{huang2022layoutlmv3, wang2023docllm, lu2024bounding, hu2024mplug, zhang2025dockylin}.

However, the transition to long-context MDU reveals the \emph{scalability limits} of these architectures. Real-world documents (spanning hundreds of pages with dense distractors) overwhelm the context windows of standard MLLMs~\cite{ma2024mmlongbench, deng2025longdocurl}. 
To address this, recent research effectively reformulates MDU as an information retrieval problem. The \emph{Page-as-Image} paradigm, exemplified by DSE~\cite{ma2024unifying} and ColPali~\cite{faysse2024colpali}, treats document pages as atomic visual units for retrieval. 
Subsequent frameworks like VisRAG~\cite{yu2024visrag}, SV-RAG~\cite{chen2024sv}, and M3DocRAG~\cite{cho2024m3docrag} integrate these visual retrievers into standard RAG pipelines. 
Yet, these systems largely rely on one-shot retrieval, assuming that semantic similarity in the embedding space serves as a perfect proxy for reasoning utility. This assumption that breaks down under complex, multi-hop query logic.

\smallskip
\noindent\textbf{Retrieval-Augmented Generation}.
RAG systems generally fall into two strategic paradigms: Static Accumulation and Dynamic Interaction.
\textbf{\emph{One-shot RAG}}, the early paradigm in both text~\cite{lewis2020retrieval, karpukhin-etal-2020-dense, gao-etal-2023-precise} and multimodal domains~\cite{chen2022murag, hu2023reveal}, operates linearly: retrieve $k$ chunks, then generate. While computationally efficient in tasks such as knowledge-intensive QA~\cite{marino2019ok, schwenk2022okvqa}, it lacks the mechanism to correct early retrieval failures. 
Even advanced late-interaction visual retrievers inspired by ColBERT~\cite{santhanam2022colbertv2}, such as the FLMR series~\cite{lin2022retrieval, lin2023fine, lin2024preflmr}, remain brittle against \emph{similarity traps} where semantically close but factually irrelevant distractors crowd out true evidence.
In MDU, FRAG~\cite{huang2025frag} follows this one-shot RAG pattern with a vector-less MLLM page scorer.

\textbf{\emph{Iterative RAG}} interleaves retrieval and reasoning~\cite{trivedi2023interleaving,shao2023enhancing,jiang2025retrieve}.
In MDU, this paradigm has permeated it with distinct strategies. MDocAgent~\cite{han2025mdocagent} employs a hybrid retrieval strategy combining page-level visual retrievers with textual retrievers to leverage complementary signals, while SimpleDoc~\cite{jain2025simpledoc} extends this via multi-turn retrieval, progressively refining candidate evidence using page-level summaries. SLEUTH~\cite{liu2026resolving} sequentially records page-wise clues, screens retrieved pages, and selects a difficulty-aware reasoning mode to construct a evidence-dense context. 
While dynamic methods allow for course correction, these systems still execute a single greedy chain conditioned on potentially noisy intermediate evidence.
{However, in MDU setting, the retrieval environment is notoriously noisy. A single retrieval step often yields incomplete evidence. Since these agents lack global oversight, they treat this noisy context as ground truth, generating biased follow-up queries.}

Inference-time scaling methods such as Tree of Thoughts~\cite{yao2023tree} and LATS~\cite{zhou2024language} compare multiple reasoning paths. Existing MDU agents instead execute a single greedy trajectory, whereas \method{} evaluates branched action trajectories using explicit memory states. Its contribution is the MDU-specific action space, state construction, and hybrid value signal for such lookahead (\cref{ssec:mcts_design}).


\section{Problem Formulation}
\label{sec:problem}

We first formalize the MDU task and analyze its limitations in long-context scenarios. We then reformulate MDU as an inference-time sequential decision process to address these limitations, concluding with our core trajectory optimization objective.

\begin{definition}[Multimodal Document Understanding]
Let $q$ be a natural language query and $\mathcal{D} = \{p_1, p_2, \dots, p_N\}$ be a multimodal document consisting of $N$ pages. Each page $p_i$ is a multimodal unit containing dense text, complex layouts, and visual objects (e.g., charts, figures, and tables). The objective is to generate a textual answer $y$ that is factually grounded in $\mathcal{D}$.
\end{definition}


In short-context scenarios, this problem is typically modeled as a direct conditional generation task, maximizing $P(y \mid q, \mathcal{D})$. 
However, in long-context settings where $N$ is large (typically, $N > 100$), directly modeling this probability is computationally intractable and prone to noise. 
Consequently, the problem is often factorized into selecting a compact \textbf{\emph{evidence set}} $\mathcal{E} \subset \mathcal{D}$ (where $|\mathcal{E}| \ll N$) that contains sufficient information to derive $y$.
Nevertheless, constructing $\mathcal{E}$ is non-trivial and cannot be effectively solved by conventional RAG pipelines (\cref{fig:comparision}).


\smallskip
To address these issues, we reformulate MDU \textit{not} as a static mapping, but as an \textbf{online sequential decision-making process}. 
Under this framework, complex query resolution is decomposed into a chain of atomic operations, allowing the model to dynamically utilize distinct capabilities at each step.
Unlike training-based Reinforcement Learning that optimizes policy weights, our approach aims to identify a high-utility trajectory $T$ under a finite inference budget. The trajectory step-wise constructs the evidence set $\mathcal{E}$ toward generating a correct answer.
We define the process as a tuple $(\mathcal{S}, \mathcal{A}, \mathcal{T}, \mathcal{R})$:
\begin{itemize}[leftmargin=*]
    \item \textbf{State Space $\mathcal{S}$:} Let $s_t \in \mathcal{S}$ denote the state of the agent at step $t$. Crucially, $s_t$ is not merely a document index, but a \emph{semantic snapshot} of the reasoning progress. Formally, $s_t = \{ \mathcal{E}_t, \mathcal{M}_t, h_t \}$, where $\mathcal{E}_t$ represents the current evidence set, $\mathcal{M}_t$ represents the unified memory (accumulated visual facts from $\mathcal{E}_t$), and $h_t$ represents the reasoning history (the chain-of-thought generated thus far).

    \item \textbf{Action Space $\mathcal{A}$:} At each step $t$, the agent selects an action $a_t \in \mathcal{A}$ to interact with the environment. As detailed in~\cref{ssec:state_action_design}, actions are categorized into: \textit{Retrieve} (retrieving pages), \textit{Read} (extracting new evidence into $\mathcal{M}_t$), or \textit{Reason} (updating the thought process $h_t$).
    
    \item \textbf{Transition $\mathcal{T}$:} Executing action $a_t$ on state $s_t$ transitions the system to a new state $s_{t+1}$ via a transition function: $s_{t+1} \leftarrow \mathcal{F}(s_t, a_t)$. A complete reasoning process forms a trajectory $T = (s_0, a_0, \dots, s_\tau)$, which terminates when the agent determines sufficient evidence has been gathered, yielding a final answer $y$ derived from $s_\tau$.

    \item \textbf{Reward $\mathcal{R}$:} The environment provides feedback to evaluate transition quality. Since ground-truth labels for intermediate actions are unavailable, the reward is \emph{sparse and delayed}: a non-zero reward $R(s_\tau)$ is computed only at the terminal state $s_\tau$.
\end{itemize}

\smallskip
This formulation reveals the core difficulty: the space of possible trajectories is combinatorial. For example, a simple 3-step reasoning chain over 100 pages yields millions of potential [Retrieve $\to$ Read $\to$ Reason] combinations. Greedy strategies can get stuck in local optima (e.g., committing to the first ``promising-looking'' distractor). We thus define the following ideal trajectory-selection objective:
\begin{theorem*}[Action Trajectory Optimization for MDU, \method{}]
Given a query $q$ and document $\mathcal{D}$, the ideal action trajectory $T^*$ is defined as the trajectory that maximizes expected reward:
\begin{equation}
    T^* = \operatorname*{arg\,max}\nolimits_{T \in \mathcal{T}} \mathbb{E}[R(T)].
\end{equation}
\end{theorem*}

\noindent\textbf{MCTS-based Value Estimation for \method{}.}
Directly solving this objective is intractable due to the sparse, delayed reward $R(T)$. We cannot wait until the end of a trajectory to know if a retrieval step was useful. Thus, the objective above should be read as an ideal target for inference-time trajectory selection, while the practical challenge is to estimate the utility of partial trajectories under a finite budget. To bridge this gap, \method{} adopts Monte Carlo Tree Search (MCTS) as an \emph{online value estimator}.
Unlike standard MCTS in games where states are fully observable, \method{} operates in a \emph{Latent Belief Space}, a probabilistic manifold where the true ``state'' (the answer location) is hidden. To make this search tractable, we instantiate the search structure as follows.

\begin{definition}[Semantic Belief Tree]
We instantiate the search space as a \emph{Semantic Belief Tree} where each node represents a cumulative reasoning state. A node is defined as a tuple $\langle s, N(s), V(s) \rangle$:
\begin{enumerate}[leftmargin=*]
    \item $s \in \mathcal{S}$ is the reasoning state (encompassing current evidence $\mathcal{E}$ and memory $\mathcal{M}$);
    \item $N(s)$ is the visit count, tracking exploration density; and
    \item $V(s)$ is $s$'s \emph{estimated value}, approximating $\mathbb{E}[R(T \mid s)]$.
\end{enumerate}
Contextual variables $q$ and $\mathcal{D}$ serve as global constants, and edges represent atomic actions $a \in \mathcal{A}$. The value estimates $V(s)$ are dynamically updated via \emph{backpropagation}, where the terminal reward $R(s_\tau)$ from a completed trajectory is propagated to all ancestor nodes to refine the utility of the reasoning path.
\end{definition}


\begin{figure*}[htb]
    \centering
    \includegraphics[width=0.9\linewidth]{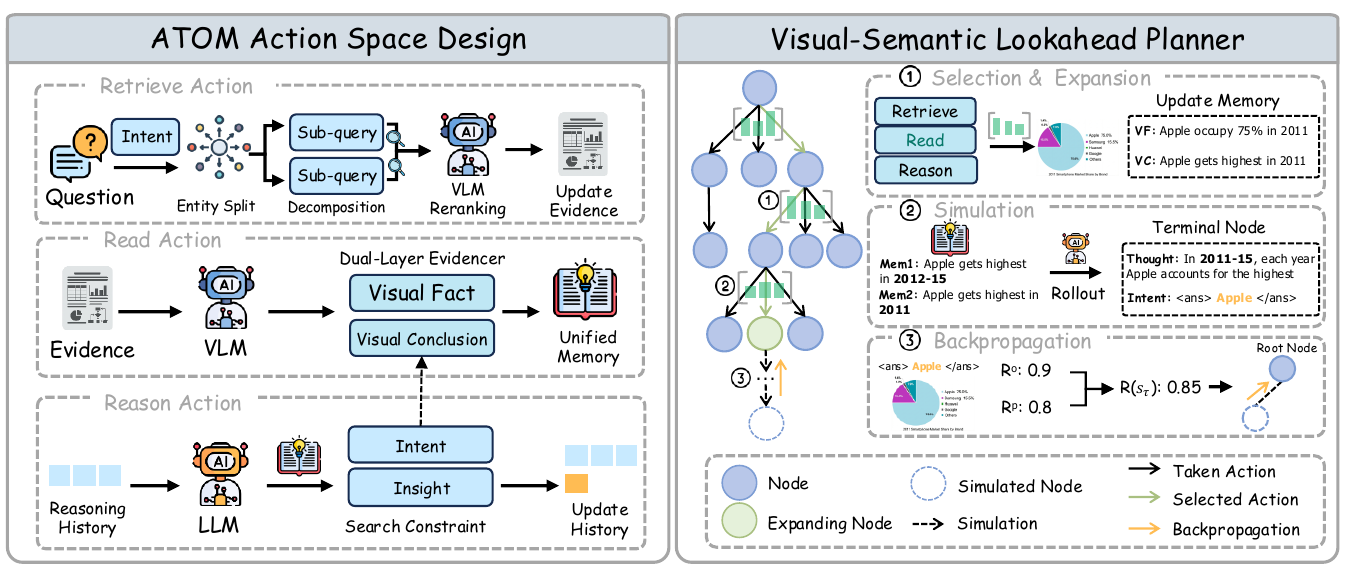}
    \Description{ATOM Framework Overview: (Left) Retrieve, Read, and Reason update a dual-layer Unified Memory along each trajectory. (Right) VSLP selects, simulates, and backpropagates hybrid values over candidate trajectories.}
    \caption{\method{} Framework Overview: 
    (Left) \texttt{Retrieve}, \texttt{Read}, and \texttt{Reason} update a dual-layer Unified Memory along each trajectory. (Right) VSLP selects, simulates, and backpropagates hybrid values over candidate trajectories.}
    \label{fig:mcts}
\end{figure*}

\section{The \method{} Framework}
\label{sec:method}

We propose \method{}, a training-free framework that reformulates MDU as a dynamic trajectory optimization problem. The core intuition stems from the \emph{Separation of Concerns} principle: complex visual reasoning requires distinct modules for perception, memory search, and executive function. Unlike standard end-to-end models that entangle these capabilities, \method{} decouples the reasoning pipeline into a closed-loop system (see Figure~\ref{fig:mcts}) where a central planner orchestrates a specialized action space:
\begin{itemize}[leftmargin=*]
    \item \textbf{Atomic Action Space} (Figure~\ref{fig:mcts} Left) provides the executable operators designed for the planner. The {\texttt{Retrieve}} module decomposes high-level intent into targeted sub-queries to escape local similarity traps. The {\texttt{Read}} module parses visual pages into a structured, dual-layer unified memory (separating objective visual facts from subjective conclusions). Finally, the {\texttt{Reason}} module synthesizes insights from memory to update the global reasoning plan, steering the agent toward the final answer.
    
    \item \textbf{Visual-Semantic Lookahead Planner} (Figure~\ref{fig:mcts} Right) acts as the central executive, navigating the probabilistic belief tree to select a high-utility action sequence under a finite budget. The planner operates through a dynamic, continuous cycle: \ding{172} \textbf{\emph{Selection \& Expansion}} balances exploration and exploitation to identify the most promising next step; \ding{173} \textbf{\emph{Simulation}} ``looks ahead'' by hypothetically playing out future reasoning steps to estimate a path's potential success; and \ding{174} \textbf{\emph{Backpropagation}} propagates the estimated value, combining retrieval quality and answer confidence, upward to refine the agent's decision-making strategy.

\end{itemize}

This architecture unlocks the latent reasoning power of off-the-shelf MLLMs, allowing performance to benefit from the test-time compute budget. In the remainder of this section, we detail the specific design of actions in Section~\ref{ssec:state_action_design} and VSLP in Section~\ref{ssec:mcts_design}.

\subsection{Atomic Action Space Design}
\label{ssec:state_action_design}

To navigate the complex document environment effectively, we define three specialized operators that map high-level goals to executable steps. These actions are designed to decouple the cognitive load of  retrieval, read and reasoning.

\smallskip
\noindent\textbf{1. \texttt{Retrieve} Action}.
Standard retrieval often fails due to \emph{Distractor Flooding}, where pages sharing high lexical overlap crowd out true evidence. To refresh the evidence set $\mathcal{E}_{t+1}$, $\texttt{Retrieve}$ executes the following steps:
\begin{enumerate}[leftmargin=*]
    \item \textbf{Entity Split \& Decomposition}: The intent is parsed into fine-grained {sub-questions} (e.g., ``Revenue Table of 2011'', ``Revenue Table of 2012''). This design is intended to reduce competition from superficial matches and improve coverage of multi-hop constraints. We employ ColPali~\cite{faysse2024colpali} to perform independent retrieval for each sub-query.
    \item \textbf{VLM Reranking \& Adaptive Filtering}: Retrieved candidates are scored by a VLM reranker. To avoid the noise inherent in fixed top-$k$ cutoffs, we apply adaptive max-spectral-gap thresholding on the relevance scores. This adaptively separates the high-confidence ``signal'' subset from the ``noise'' tail, keeping the updated evidence set $\mathcal{E}_{t+1}$ focused (see Appendix~\ref{apd:vlm_rerank}).
\end{enumerate}

\smallskip
\noindent\textbf{2. \texttt{Read} Action}.
The challenge of \emph{Scattered Information} requires the agent to hold partial information without premature closure. $\texttt{Read}$ parses retrieved visual data into the unified memory $\mathcal{M}_t$:
\begin{equation}
    \mathcal{M}_{t+1} \leftarrow \texttt{Read}(h_t, \mathcal{E}_t) \cup \mathcal{M}_t.
\end{equation}
Directly generating a high-level answer based on partial evidence is hazardous. To this end, we design $\texttt{Read}$ to produce a \textbf{\emph{Dual-Layer Evidencer}}, conditioned on the current exploration intent:
\begin{enumerate}[leftmargin=*]
    \item \textbf{Visual Facts (Objective)}: Raw, verifiable extractions (e.g., specific cell values, axis labels, or OCR snippets). These serve as immutable building blocks for downstream logic.
    \item \textbf{Visual Conclusions (Subjective)}: Intent-conditioned synthesis (e.g., ``Apple had the highest revenue in 2011'').
\end{enumerate}
By maintaining this duality, the planner can distinguish between \emph{what the document explicitly states} (Facts) and \emph{what the model infers} (Conclusions), robustly piecing together scattered evidence across multiple reasoning steps.
Our ablation studies in~\cref{sec:exp_ablation} show that this combination performs better than using conclusions alone in the evaluated setting.

\smallskip
\noindent\textbf{3. \texttt{Reason} Action}.
This action functions as the ``brain'' of the agent. It does not interact with the document but operates on the \emph{unified memory} $\mathcal{M}_t$ to update the reasoning history $h_t$. Its primary role is to synthesize {step-wise insights} from collected evidence and formulate precise next-step {requirements} (exploration intents):
\begin{equation}
    h_{t+1} \leftarrow \texttt{Reason}(h_t, \mathcal{M}_t) \cup h_t.
\end{equation}
Crucially, this action performs \emph{Cross-Modal Query Transformation}. It translates high-level semantic gaps (e.g., ``brand with highest revenue''), which often fail in vector space, into structural {Search Constraints} (e.g., ``locate tables containing revenue information''), effectively bridging the \emph{Alignment Gap}.

\begin{example}
\textsc{User Query} $\Rightarrow$ ``Which mobile phone brand had the highest revenue between 2011 and 2015?''
\textsc{Alignment Gap}  $\Rightarrow$ The document contains no single sentence stating the answer; relying on semantic similarity yields irrelevant marketing text. 
\textsc{Action Output} $\Rightarrow$ $\texttt{Reason}$ synthesizes a structural constraint as follows. \\
\texttt{Insight: I need Revenue Data for each year. Intent: ``Revenue Table or Chart from 2011 to 2015''}.
\end{example}

\subsection{Visual-Semantic Lookahead Planner}
\label{ssec:mcts_design}

Building on the formulation in~\cref{sec:problem}, we treat long-context MDU as a dynamic {action trajectory optimization} problem over a probabilistic belief space.
The core challenge lies in the non-convex nature of the search landscape: a greedy agent easily gravitates toward local optima, i.e., the ``similarity traps'' where visual distractors mimic relevant evidence.
To overcome this, we employ a search-based inference strategy in our planner that estimates the long-term \emph{Value of Information} (VoI) for intermediate actions. 
Unlike standard MCTS, which operates on fully observable game states, our planner navigates a {Semantic Belief Tree} in which each node $s = \{ \mathcal{E}, \mathcal{M}, h \} $ represents a snapshot of the agent's partial understanding. The planner orchestrates the atomic action space $\mathcal{A} = \{ \texttt{Retrieve}, \texttt{Read}, \texttt{Reason}\}$ via a three-phase optimization loop (Figure~\ref{fig:mcts} Right) 
that allocates a finite exploration budget across candidate trajectories. A detailed description of the VSLP procedure is provided in Appendix~\ref{apd:planner_algorithm}.

\smallskip
\noindent\textbf{\ding{172} Selection \& Expansion}.
The planner traverses the belief tree from the root $s_0$ to identify the most promising frontier for exploration. To balance the exploitation of high-likelihood evidence paths against the exploration of uncertain document sections, we employ the Upper Confidence Bound for Trees (UCT) criterion. At each node $s_t$, the planner selects the action $a^*$ that maximizes:
\begin{equation}
\textcolor{black}{a^* = \arg\max_{a \in \mathcal{A}} \left( \widehat Q(s_t, a) + C \cdot \sqrt{\frac{\ln\max\{1,N(s_t)\}}{\max\{1,N(s_t, a)\}}} \right),}
\end{equation}
where $Q(s_t, a)$ estimates the expected solvability of the path, $C$ is the UCT exploration constant, and the second term provides an exploration bonus inversely proportional to visit count $N$. For an unvisited edge, $\widehat Q(s_t,a)=0.5$; otherwise, $\widehat Q(s_t,a)=Q(s_t,a)$. The $\max\{1,\cdot\}$ terms define the zero-visit case without forcing unvisited actions to be expanded first.
This selection policy effectively constructs an \emph{asymmetric search tree}, allocating computational budget preferentially to trajectories that exhibit high semantic alignment with the query intent.
Upon reaching a leaf, the algorithm expands by executing the selected atomic action (e.g., $\texttt{Retrieve}$), instantiating the new child node $s_{t+1}$.

\smallskip
\noindent\textbf{\ding{173} Simulation}.
To estimate the reward of the newly expanded node $s_{t+1}$ without the cost of exhaustive search, we execute a \emph{Hypothesis Verification Rollout}. Unlike the tree search phase, this simulation employs a lightweight Policy Model to perform a stochastic depth-limited rollout. Specifically, the rollout policy $\pi(a \mid s_t)$ is defined as the normalized action distribution produced by the lightweight policy model described in Appendix~\ref{apd:llm_score}. At each rollout state, the model's option-token probabilities are normalized over \texttt{Retrieve}, \texttt{Read}, and \texttt{Reason}, and the next action is sampled from the resulting categorical distribution. The policy autonomously predicts and executes a sequence of actions until a \texttt{Reason} decision point or a terminal state is reached.

\emph{Early Termination Design}: 
We terminate a rollout when the policy selects \texttt{Reason}, which synthesizes the current Unified Memory into a provisional conclusion or next-step intent. This action provides a natural ``decision point'' for evaluating the accumulated evidence, rather than implying that the query has already been solved. The resulting hybrid reward is immediately backpropagated, allowing UCT to favor well-supported trajectories and deprioritize weak ones. Thus, the rollout serves as a diagnostic probe: \textit{``If we commit to this evidence path, how promising is it for producing a correct answer?''}
Ablation studies in~\cref{sec:exp_ablation} show that this early-termination strategy outperforms the greedy rolling out in the evaluated setting.

\smallskip
\noindent\textbf{\ding{174} Backpropagation}.
A critical bottleneck in open-ended reasoning is the {Reward Sparsity Problem}: intermediate actions (e.g., reading a table) lack intrinsic ground truth. To provide dense supervision, we introduce a \emph{Hybrid Value Function} that combines evidence-verification confidence with process quality.
Upon terminating a rollout at state $s_\tau$, we compute the trajectory reward $R(s_\tau)$:
\begin{equation}
\label{eqaution:reward}
    R(s_\tau) \gets \eta \cdot R^o + (1-\eta) \cdot R^p,
\end{equation}
where the outcome reward $R^o$ measures evidence-verification confidence, whether the generated answer and reasoning are supported by the accumulated visual evidence (set to 0 if no answer is derived); and the process reward $R^p$ is the average VLM Reranker relevance score over all visual pages integrated into memory during the rollout (set to 0 for empty memory). The exact verification prompt and its normalized option-token scoring are provided in Appendix~\ref{apd:prompt} and \cref{eq:outcome_reward}.
This composite formulation provides a heuristic trajectory-level value signal: even if a trajectory fails to yield a conclusive answer ($R^o=0$), $R^p$ supplies evidence-quality feedback intended to help distinguish irrelevant paths from promising but incomplete paths. This reward is backpropagated to update $Q(s,a)$ for all ancestor nodes, refining the search toward high VOI trajectories.

\smallskip
\noindent\textbf{Search Termination}.
The procedure concludes upon accumulating a preset quota of terminal trajectories. A trajectory terminates when it either generates a conclusive answer \texttt{<ans>} (via \texttt{Reason}) or reaches the maximum allowable depth. A depth-limited trajectory without an answer receives $R^o=0$. The final answer is selected from the terminal node with the highest combined reward.

\subsection{Technical Discussions}
\label{ssec:discussions}

\noindent\textbf{MDU-Specific Search Design}.
\method{} builds on MCTS with three design choices tailored to multimodal document reasoning.
First, we redefine the \emph{state space} from static boards to a dynamic \emph{unified memory}, optimizing for {Information Completeness} rather than simple progression.
Second, we replace stochastic simulation with a \emph{Lookahead-as-Evaluation} mechanism; by enforcing early termination, we create a ``validity probe'' that reduces additional free-form generation after an answer first appears, aiming to limit {Propagated Misguidance}.
Third, we address sparse \emph{rewards} via a \emph{hybrid value function}, fusing evidence quality with outcome confidence to provide a heuristic signal for navigating the \emph{Paradox of Path Length}.


\smallskip
\noindent\textbf{Complexity Analysis}.
We formally analyze the inference cost, letting $\mathtt{c}$ denote the average combined cost of retrieval, reading, and reasoning, and $\mathtt{c}_{\pi}$ denote the lightweight policy cost (where $\mathtt{c}_{\pi} \ll \mathtt{c}$).
Standard iterative RAG executes a linear chain. Given a step limit $\ell$, its complexity is $\mathcal{O}(\ell \cdot \mathtt{c})$.
In contrast, \method{} constructs a search tree with effective breadth $B$ (i.e., number of next-step explores) and average search depth $d$, yielding $\mathcal{O}(B \cdot d \cdot \mathtt{c})$.
While \method{} incurs a higher absolute cost, the experiments evaluate whether this trade-off produces useful accuracy gains under the tested budgets.
As evidenced by the cost-effectiveness analysis in \cref{fig:additional_ana}(b), higher token consumption by iterative RAG methods such as MDocAgent~\cite{han2025mdocagent} does not consistently produce proportional performance gains in the evaluated setting.
Our ablation study (\cref{sec:exp_ablation}) compares VSLP with a planning-style greedy variant that retains the same action modules and default settings but removes VSLP lookahead; VSLP improves accuracy by 5.04 percentage points in this experiment. Together, these results suggest that explicit lookahead uses the additional inference budget more effectively than greedy execution in this experiment.

\begin{table*}[t]
    \centering
    \footnotesize
    \caption{Comparison on four multimodal benchmarks and their averages using \texttt{GLM-4.6V} and \texttt{Qwen2.5-VL} backbones. We report Accuracy (\textbf{Acc.}, unit: \%) and Retrieval Hit Rate (\textbf{Hit}, unit: \%). Subscripts denote gaps vs. the best baseline (\textcolor{nicegreen}{gain} / \textcolor{nicered}{decline}). \textbf{Bold} indicates best results. For \textsf{PaperTab} and \textsf{FetaTab} datasets without ground truth pages, Hit is omitted.}
    \label{tab:main_results}
    \renewcommand{\arraystretch}{0.5}
    \setlength{\aboverulesep}{1.2pt}
    \setlength{\belowrulesep}{1.2pt}
    \resizebox{0.96\textwidth}{!}{
    \begin{tabular}{l l l l l l l l l}
    \toprule
    \multirow{2}{*}{\textbf{Backbone}} & \multirow{2}{*}{\textbf{Method}} & 
    \multicolumn{2}{l}{\textbf{\textsf{MMLongBench}}} & 
    \multicolumn{2}{l}{\textbf{\textsf{LongDocURL}}} & 
    \textbf{\textsf{PaperTab}} & 
    \textbf{\textsf{FetaTab}} & 
    \textbf{\textsf{Avg.}} \\
    \cmidrule(lr){3-4} \cmidrule(lr){5-6} \cmidrule(lr){7-7} \cmidrule(lr){8-8} \cmidrule(lr){9-9}
    & & \textbf{Acc.} & \textbf{Hit} & \textbf{Acc.} & \textbf{Hit} & \textbf{Acc.} & \textbf{Acc.} & \textbf{Acc.} \\
    \midrule
    
    \multicolumn{1}{l}{\color{gray}\texttt{Qwen-Long}} & \color{gray}\FullDoc{} & \color{gray}53.75 & \color{gray}100 & \color{gray}58.57 & \color{gray}100 & \color{gray}38.42 & \color{gray}73.76 & \color{gray}56.13 \\
    \multicolumn{1}{l}{\color{gray}\texttt{GPT-5.2}} & \color{gray}\FullDoc{} & \color{gray}61.96 & \color{gray}100 & \color{gray}66.11 & \color{gray}100 & \color{gray}55.73 & \color{gray}77.78 & \color{gray}65.40 \\
    \multicolumn{1}{l}{\color{gray}\texttt{Qwen3-30B}} 
      & \color{gray}\ZeroShot{} (text) 
      & \color{gray}17.32 & \color{gray}0
      & \color{gray}6.80 & \color{gray}0
      & \color{gray}4.33 
      & \color{gray}5.22 
      & \color{gray}8.42 \\
    \midrule
    
    \multirow{8}{*}{\texttt{GLM-4.6V}} 
    & \color{gray}\ZeroShot{}
      & \color{gray}17.23 & \color{gray}0
      & \color{gray}10.06 & \color{gray}0
      & \color{gray}3.31 
      & \color{gray}5.02 
      & \color{gray}8.91 \\
    & \color{gray}\Oracle{} 
      & \color{gray}63.18 & \color{gray}100
      & \color{gray}71.10 & \color{gray}100
      & \color{gray}- 
      & \color{gray}- 
      & \color{gray}- \\
    
    & \FRAG{}       & 58.11 & 74.56 & 64.73 & 65.99 & 50.13 & 76.87 & 62.46 \\
    & \MMM{}   & 57.84 & 75.74 & 65.42 & 72.79 & 42.98 & 71.35 & 59.40 \\
    & \MDoc{} & 56.19 & 75.74 & 62.06 & 72.79 & 52.93 & 70.18 & 60.34 \\
    & \SimpleDoc{} & 56.65 & 61.89 & 63.44 & 59.01 & 47.07 & 69.78 & 59.24 \\
    & \SLEUTH{} & 55.09 & 75.74 & 62.84 & 72.79 & 43.00 & 71.06 & 58.00 \\
    
    & \cellcolor{oursbg}\textbf{\method{} (Ours)} 
      & \cellcolor{oursbg}$\textbf{63.06}_{\textcolor{nicegreen}{+4.95}}$ & \cellcolor{oursbg}$\textbf{78.58}_{\textcolor{nicegreen}{+2.84}}$
      & \cellcolor{oursbg}$\textbf{68.77}_{\textcolor{nicegreen}{+3.35}}$ & \cellcolor{oursbg}$\textbf{74.34}_{\textcolor{nicegreen}{+1.55}}$
      & \cellcolor{oursbg}$\textbf{55.97}_{\textcolor{nicegreen}{+3.04}}$ 
      & \cellcolor{oursbg}$\textbf{77.26}_{\textcolor{nicegreen}{+0.39}}$ 
      & \cellcolor{oursbg}$\textbf{66.27}_{\textcolor{nicegreen}{+3.81}}$ \\
    
    \midrule
    
    \multirow{8}{*}{\texttt{Qwen2.5-VL}} 
    & \color{gray}\ZeroShot{} 
      & \color{gray}22.27 & \color{gray}0
      & \color{gray}7.09 & \color{gray}0
      & \color{gray}0.25 
      & \color{gray}1.38 
      & \color{gray}7.75 \\
    & \color{gray}\Oracle{} 
      & \color{gray}61.78 & \color{gray}100 
      & \color{gray}71.31 & \color{gray}100
      & \color{gray}- 
      & \color{gray}- 
      & \color{gray}- \\
    
    & \FRAG{}       & 50.83 & \textbf{83.08} & 60.77 & 73.10 & \textbf{48.35} & 72.34 & 58.07 \\
    & \MMM{}   & 44.91 & 75.74 & 62.80 & 72.79 & 39.19 & 70.18 & 54.27 \\
    & \MDoc{} & 51.33 & 75.74 & 67.96 & 72.79 & 41.48 & 73.84 & 58.65 \\
    & \SimpleDoc{} & 49.13 & 51.24 & 66.67 & 61.60 & 45.55 & 69.39 & 57.69 \\
    & \SLEUTH{} & 46.93 & 75.74 & 64.30 & 72.79 & 45.04 & 66.73 & 55.75 \\
    & \cellcolor{oursbg}\textbf{\method{} (Ours)} 
      & \cellcolor{oursbg}$\textbf{58.39}_{\textcolor{nicegreen}{+7.06}}$ & \cellcolor{oursbg}$81.30_{\textcolor{nicered}{-1.78}}$
      & \cellcolor{oursbg}$\textbf{70.28}_{\textcolor{nicegreen}{+2.32}}$ & \cellcolor{oursbg}$\textbf{74.05}_{\textcolor{nicegreen}{+0.95}}$
      & \cellcolor{oursbg}$46.19_{\textcolor{nicered}{-2.16}}$ 
      & \cellcolor{oursbg}$\textbf{74.21}_{\textcolor{nicegreen}{+0.37}}$ 
      & \cellcolor{oursbg}$\textbf{62.27}_{\textcolor{nicegreen}{+3.62}}$ \\
    \bottomrule
    \end{tabular}
    }
\end{table*}

\section{Experiments}
\label{sec:experiments}

Our empirical study on \method{} aims to address:
\begin{itemize}[leftmargin=*, nosep] 
    \item \textbf{RQ1}: Can \method{} outperform SOTA one-shot and iterative RAG baselines across diverse MDU benchmarks? (Section~\ref{sec:exp_main_result})
    \item \textbf{RQ2}: What is the individual contribution of the specialized atomic actions and the Lookahead Planner? (Section~\ref{sec:exp_ablation})
    \item \textbf{RQ3}: How does performance scale with retrieval budget and what is the cost-benefit analysis? (Section~\ref{ssec:sensitivity_efficiency_analysis})
\end{itemize}

\subsection{Experiment Setup} 
\label{sec:exp_settings}

\noindent\textbf{Baselines}.
We compare \method{} against five SOTA MDU approaches of two distinct RAG paradigms:
\begin{itemize}[leftmargin=*]
\item \emph{One-shot RAG}: (1) \textbf{\FRAG{}}~\cite{huang2025frag} employs a VLM-based scorer to rank document pages globally, while (2) \textbf{\MMM{}}~\cite{cho2024m3docrag} utilizes dense visual retrieval.

\item \emph{Iterative RAG}: (3) \textbf{\MDoc{}}~\cite{han2025mdocagent} hybridizes visual and textual retrieval within a multi-agent framework, whereas (4) \textbf{\SimpleDoc{}}~\cite{jain2025simpledoc} uses an LLM to iteratively plan and refine retrieval queries based on page-level summaries. (5) \textbf{\SLEUTH{}}~\cite{liu2026resolving} performs agentic MDU information extraction. As no official implementation of \SLEUTH{} was available, we report our reproduction under the same experimental setup (see Appendix~\ref{ssec:exp_details}).

\end{itemize}
To bound performance capabilities, we also include: (6) \textbf{\ZeroShot{}} where the backbone answers solely via parametric knowledge, assessing the base hallucination rate, and (7) \textbf{\Oracle{}}, where the backbone is provided with ground-truth evidence, establishing the theoretical reasoning ceiling independent of retrieval.
We further include (8) \textbf{\FullDoc{}}, a closed-source reference setting in which the entire PDF is directly provided to either \texttt{Qwen-Long} or \texttt{GPT-5.2} for question answering, without an explicit retrieval stage. Its Hit Rate is 100 by construction because every document page is included.

\smallskip
\noindent\textbf{Datasets and Evaluation Protocols}.
Following established protocols~\cite{jain2025simpledoc}, we evaluate performance on four large-scale benchmarks that stress-test distinct MDU capabilities:
\begin{itemize}[leftmargin=*]
\item \emph{Long-Context Reasoning}: We employ \textbf{\textsf{MMLongBench}}~\cite{ma2024mmlongbench} (Avg. 47.7 pages per document) and \textbf{\textsf{LongDocURL}}~\cite{deng2025longdocurl} (Avg. 86.6 pages), which challenge LLMs with extreme page lengths and complex evidence across dense text, charts, and layouts.
\item \emph{Table-Centric Question Answering}: We utilize \textbf{\textsf{PaperTab}}~\cite{hui2024uda} (Avg. 11.0 pages) and \textbf{\textsf{FetaTab}}~\cite{hui2024uda} (Avg. 14.9 pages), specialized datasets focusing on structured data extraction from scientific papers and open-domain tables, respectively.
\end{itemize}

We employ two rigorous metrics to assess reasoning and retrieval quality.
(1) \textbf{\emph{Answer Quality (Binary Accuracy)}} is judged by \texttt{GPT-5.2} at temperature 0;
(2) \textbf{\emph{Localization Quality (Hit Rate)}} requires \emph{all} gold pages and is unavailable for the table datasets. 
Since PaperTab and FetaTab do not provide page-level ground-truth annotations, Hit Rate is not applicable to these datasets.
Dataset statistics remain in Appendix~\ref{ssec:exp_details}, and the judge prompt and cross-judge agreement analysis are in Appendix~\ref{sssec:judge_robustness}.

\smallskip
\noindent\textbf{Implementation Details}.

{\emergencystretch=1.5em
All methods use \texttt{ColQwen-2.5} for visual retrieval; \MDoc{} additionally retains \texttt{ColBERTv2}~\cite{santhanam2022colbertv2}. For \texttt{Read}, we use \texttt{GLM-4.6V}\allowbreak\texttt{(-Flash-9B)}~\cite{vteam2025glm45vglm41vthinkingversatilemultimodal} or \texttt{Qwen2.5-VL}\allowbreak\texttt{(-Instruct-32B)}~\cite{bai2025qwen2}, while \texttt{Qwen3-30B}\allowbreak\texttt{(-A3B-Thinking)}~\cite{yang2025qwen3} performs \texttt{Reason} and \texttt{Retrieve}. \method{} uses at most three terminal trajectories, depth six, and validation-tuned $\eta=0.5$. All methods share a cap of $k=9$ unique pages unless stated otherwise.\par}

For reproduction, we provide system prompts in Appendix~\ref{apd:prompt} and a detailed dataset and baseline description in Appendix~\ref{ssec:exp_details}.

\subsection{Overall Comparison (RQ1)} 
\label{sec:exp_main_result}

Table~\ref{tab:main_results} presents a comprehensive evaluation of \method{} against state-of-the-art across four benchmarks. By testing on two distinct backbones (\texttt{GLM-4.6V} and \texttt{Qwen2.5-VL}), we show that our trajectory optimization framework achieves strong average performance across the tested model backbones.
Clearly, the \texttt{Qwen3-30B} text-only \ZeroShot{} baseline in Table~\ref{tab:main_results} falters (Avg. Acc. $<9\%$), illustrating the importance of effective retrieval and grounding of visual evidence.

\smallskip
\noindent\ \textbf{Average Performance Across Backbones}.
\method{} achieves the highest average accuracy in both controlled visual-backbone settings, outperforming one-shot and iterative baselines. With \texttt{GLM-4.6V}, \method{} reaches \textbf{66.27\%}, exceeding the strongest baseline, \FRAG{}, by \textbf{+3.81\%}; with \texttt{Qwen2.5-VL}, it surpasses the best competitor, \MDoc{}, by \textbf{+3.62\%}. Moreover, our training-free system, which combines a 9B \texttt{GLM-4.6V} visual backbone with a \texttt{Qwen3-30B} textual backbone, outperforms the \FullDoc{} references based on strong proprietary long-context models, despite the latter receiving the entire PDF as input (\texttt{Qwen-Long}: 56.13\%; \texttt{GPT-5.2}: 65.40\%). This comparison further demonstrates the effectiveness of our methods. The accuracy gains are also supported by stronger evidence localization: on \textsf{MMLongBench}, \method{} improves Hit Rate by \textbf{+2.84\%} in the \texttt{GLM-4.6V} setting, indicating more reliable evidence discovery than the competing baselines.

\smallskip
\noindent\textbf{Performance in Long-Context Settings}.
The advantages of \method{} are most pronounced on \textsf{MMLongBench} and \textsf{LongDocURL}, datasets characterized by extreme length and high distractor density.
On \textsf{MMLongBench}, \method{} outperforms the best baselines by \textbf{+4.95\%} (\texttt{GLM}) and \textbf{+7.06\%} (\texttt{Qwen}).
On \textsf{LongDocURL}, our method achieves accuracies (68.77\% and 70.28\%) close to the {\Oracle{}} upper bounds (71.10\% and 71.31\%) in the evaluated setting.
In complex multimodal documents, the lookahead and memory mechanisms of \method{} mitigate myopic retrieval decisions and the accumulation of irrelevant evidence. This enables more reliable evidence localization and reasoning than the competing baselines.

\smallskip
\noindent\textbf{Structured Data Reasoning}.
On table-centric datasets, \method{} achieves mixed but competitive results.
For \texttt{GLM}, \method{} outperforms \MDoc{} on \textsf{PaperTab} by \textbf{+3.04\%}.
We acknowledge a slight performance dip on \textsf{PaperTab} with \texttt{Qwen} (-2.16\% vs. \FRAG{}); this is expected, as \FRAG{}'s brute-force scoring is effective for purely extractive tasks in smaller search spaces.
However, on \textsf{FetaTab}, which requires complex multi-hop reasoning over tables, \method{} regains the lead across both backbones. This suggests that while simple scoring suffices for extraction, our {dual-layer evidence} (Facts + Conclusions) provides the necessary abstraction for complex reasoning.

\smallskip
\noindent\textbf{Precision--Recall Trade-off}.
Iterative baselines such as \SimpleDoc{} and \MDoc{} outperform the static \MMM{} baseline by 4.38\% on average with \texttt{Qwen2.5-VL}, but show no comparable advantage with \texttt{GLM-4.6V}. This backbone-dependent pattern suggests a trade-off between retrieving broader evidence and preserving relevance. By evaluating alternative trajectories, \method{} better balances exploration and exploitation, achieving the highest average accuracy under both backbones. A detailed cost-benefit analysis is provided in \cref{ssec:sensitivity_efficiency_analysis}.

\subsection{Ablation Studies (RQ2)}
\label{sec:exp_ablation}

\begin{table}[t]
    \centering
    \small
    \renewcommand{\arraystretch}{0.85} 
    \setlength{\tabcolsep}{3pt}
    
    \caption{Ablation analysis on \textsf{MMLongBench} and \texttt{GLM-4.6V}. Average token consumption is reported in thousands.}
    \label{tab:ablation_study}
    
    \begin{tabular}{l c r}
        \toprule
        \textbf{Variant} & \textbf{Acc. ($\Delta$)} & \textbf{Tokens (k)} \\
        \midrule
        \rowcolor{oursbg!30} \textbf{\method{} (Full)} & \textbf{63.06} (-) & \textbf{308.0} \\
        
        \multicolumn{3}{c}{------------\textit{Ablation on Atomic Action Space}------------}  \\
        w/o \texttt{Retrieve} (Entity Split \& Decomposition) & 58.94 (\textit{-4.12}) & 313.2 \\
        w/o \texttt{Read} (Visual Facts)    & 59.12 (\textit{-3.94}) & 290.6 \\
        w/o \texttt{Read} (Visual Conclusions) & 56.19 (\textit{-6.87}) & 297.3 \\
        w/o \texttt{Reason} (Search Constraints) & 61.50 (\textit{-1.56}) & 305.4 \\
        
        \multicolumn{3}{c}{------------\textit{Ablation on Planning Policy}------------} \\
        w/o Visual-Semantic Lookahead (VSLP) & 58.02 (\textit{-5.04}) & 212.0 \\
        w/o Early Termination (Rollout) & 60.31 (\textit{-2.75}) & 317.5 \\
        \bottomrule
    \end{tabular}
\end{table}

\begin{figure*}[t]
    \centering
    \includegraphics[width=0.9\linewidth]{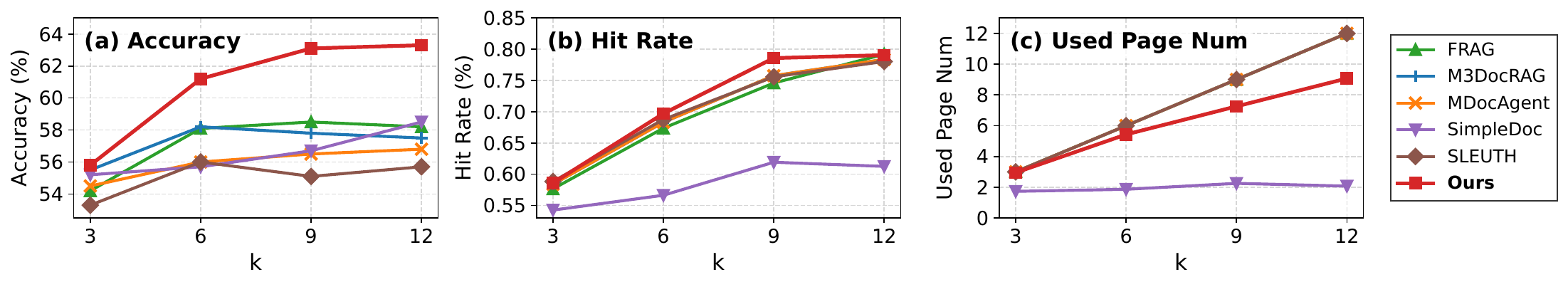}
    \Description{Impact of Retrieval Budget k on MMLongBench (GLM-4.6V): (a) Accuracy and (b) Hit Rate track generation and retrieval quality, respectively; (c) Actual used pages processed by the VLM. Note: M3DocRAG, MDocAgent and SLEUTH exhibit similar trends due to shared retrieval components.}
    \caption{Impact of Retrieval Budget $k$ on \textsf{MMLongBench} (\texttt{GLM-4.6V}): (a) Accuracy and (b) Hit Rate track generation and retrieval quality, respectively; (c) Actual used pages processed by the VLM. \textit{Note:} \MMM{}, \MDoc{} and \SLEUTH{} exhibit similar trends due to shared retrieval components.} 
    \label{fig:qa_acc_topk}
\end{figure*}

\begin{figure}[t]
    \centering
    \includegraphics[width=\linewidth]{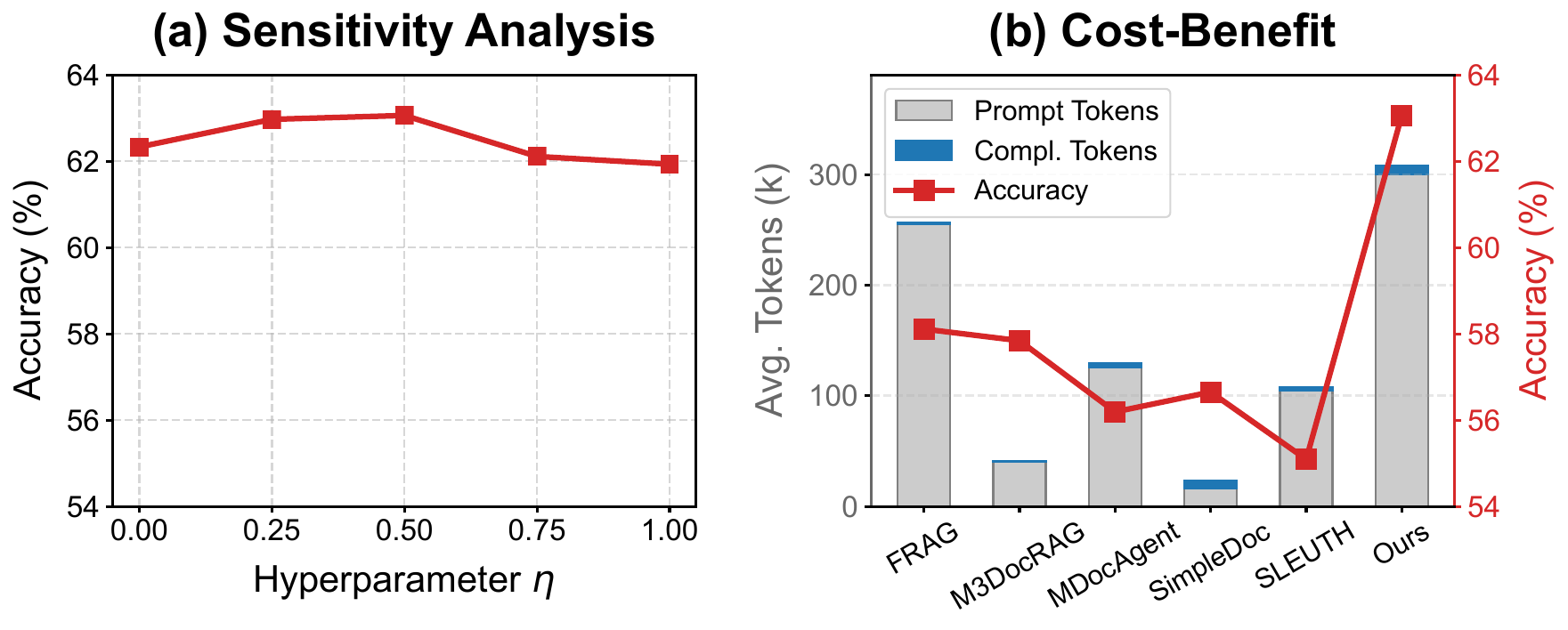}
    \Description{Sensitivity and Efficiency: (a) Factor eta vs. accuracy. (b) Token consumption vs. performance trade-off. Prompt and Compl. denote input and generated tokens, respectively.}
    \caption{Sensitivity and Efficiency: (a) Factor $\eta$ vs. accuracy. (b) Token consumption vs. performance trade-off. \textit{Prompt} and \textit{Compl.} denote input and generated tokens, respectively.}
    \label{fig:additional_ana}

\end{figure}

We analyze \method{}'s components on \textsf{MMLongBench} (Table~\ref{tab:ablation_study}), grouping variants into \textit{Atomic Action Space} and \textit{Planning Policy}. Refer to Appendix~\ref{ssec:ablation_details} for detailed definitions of the ablated variants.

\smallskip
\noindent\textbf{Impact of Action Designs}.
The ablation results indicate that \texttt{Retrieve}, \texttt{Read}, and \texttt{Reason} designs each contribute in this setting.
Notably, removing Visual Conclusions from \texttt{Read} produces the largest performance decline ($-6.87\%$), suggesting that intent-conditioned synthesis helps the reasoner bridge the \textit{Semantic Gap}.
Removing Visual Facts leads to a $3.94\%$ drop, suggesting that objective grounding contributes to answer accuracy by mitigating hallucinatory artifacts.
Furthermore, removing Entity Split \& Decomposition in \texttt{Retrieve} reduces accuracy by $4.12\%$, suggesting that fine-grained query decomposition helps mitigate \emph{Distractor Flooding} in this setting.
Finally, Removing Search Constraints in \texttt{Reason} ($-1.56\%$) indicates a benefit from explicit sub-goal formulation to translate high-level intent into actionable directives.

\smallskip
\noindent\textbf{Impact of Planning Policy.}
We further investigate the contribution of our search-based inference framework.
Replacing VSLP with a greedy action policy (w/o VSLP) reduces accuracy from 63.06\% to 58.02\%. Both variants share the same maximum 18-step action budget: \method{} explores up to three trajectories with six steps each, whereas the greedy variant follows one trajectory until answering or exhausting the budget. Their realized compute differs because the greedy policy may commit to an answer before exhausting the available steps, leaving part of the assigned exploration budget unused. The 5.04-point gain therefore reflects how the matched action budget is organized and utilized.
The full-answer rollout variant provides complementary evidence. It consumes slightly more tokens than the full method (317.5k vs.\ 308.0k) but reaches 60.31\% accuracy, 2.75 points lower. Together, these ablations highlight trajectory-level compute allocation and intermediate-state evaluation as key factors in effective inference scaling.

\subsection{Sensitivity and Efficiency Analysis (RQ3)}
\label{ssec:sensitivity_efficiency_analysis}

\noindent\textbf{Impact of Retrieval Budget $k$}.
To investigate scalability, we conduct a sensitivity analysis by varying the retrieval budget $k \in \{3, 6, 9, 12\}$. Figure~\ref{fig:qa_acc_topk} shows two trends: (1) \textbf{Positive Scaling Trend}: \method{} improves over the tested range and peaks at \textbf{63.24\%} ($k=12$). Unlike static baselines (\MMM{}, \FRAG{}) that saturate or degrade after $k=9$, this trend suggests that unified memory and adaptive filtering help use the larger evidence budget in this setting. (2) \textbf{\emph{High-Efficiency Recall}}: While \FRAG{} achieves a marginally higher Hit Rate at $k=12$ using all 12 pages, \method{} obtains comparable recall while processing fewer pages (\textbf{9.07} vs. 12.00), indicating that the planner prunes some low-value evidence before answering.

\smallskip
\noindent\textbf{Impact of Reward Balancing Factor $\eta$.}
We analyze the hyperparameter $\eta$ (\cref{eqaution:reward}), which balances outcome and process rewards. Figure~\ref{fig:additional_ana}(a) shows a bell-shaped performance curve peaking at $\eta=0.5$. Relying exclusively on outcome rewards ($\eta=1.0$) reduces performance to 61.93\%, indicating that the process signal is useful for guiding search in this setting. \method{} remains above 62\% accuracy over the tested range $\eta\in[0.25,0.75]$.


\smallskip
\noindent\textbf{Cost-Benefit.}
Figure~\ref{fig:additional_ana}(b) reports token consumption together with accuracy. \method{} incurs higher inference overhead than standard baselines but improves average accuracy by 3.81 \% over the strongest controlled baseline. In the candidate-count-aligned comparison in Appendix~\ref{sssec:compute_matched}, \method{} achieves 63.06\% accuracy with 308k tokens, outperforming three-run \FRAG{} with an LLM selector (59.12\%, 331.8k tokens). This result suggests that the gain arises from structured trajectory exploration and selection, rather than token volume alone.
Furthermore, the cost can be reduced through KV caching because visual tokens dominate VLM reranking and candidate pages remain fixed across sub-queries. We leave implementation and measurement of this optimization to future work.
We further report practical resource usage and measured runtime, repeated-run stability, hybrid-reward reliability, judge robustness, and full-dataset failure-mode validation in Appendix~\ref{sssec:practical_resources}--\ref{sssec:failure_mode_validation}.

\section{Conclusion}
\label{sec:conclusion}

We present \method{}, a training-free framework that reformulates MDU as trajectory search over memory-centric actions. Its visual-semantic lookahead planning with off-the-shelf MLLMs, \method{} improves evidence localization and reasoning in long multimodal documents. Experiments show that exploring alternative action trajectories complements conventional RAG pipelines.

Our current study focuses on single-document MDU and provides empirical evidence under a finite inference budget; formal convergence and regret guarantees remain open under dynamic retrieval signals and perceptual errors. Future work will explore more efficient search through caching and lightweight discriminators, strengthen execution consistency through deterministic tools, and extend trajectory planning to broader multimodal and multi-document QA settings.

\begin{acks}
This work was supported by the National Key Research and Development Program of China (Young Scientists Project, Grant No. 2025YFB4506800), the Fundamental and Interdisciplinary Disciplines Breakthrough Plan of the Ministry of Education of China (JYB2025XDXM103), and Ant Group's ``Research on Memory-\hspace{0pt}Augmented, Personalized Medical Agents'' project (AOR26081322771). Huan Li is the corresponding author of this paper.
\end{acks}

\bibliographystyle{ACM-Reference-Format}
\bibliography{sample-base}

\appendix

\section{Technical Details}

\subsection{Planner Algorithm and Default Hyperparameters}
\label{apd:planner_algorithm}

\begin{algorithm}[t]
\caption{Visual-Semantic Lookahead Planning}
\label{alg:vslp}
\DontPrintSemicolon
\small
\KwIn{Query $q$, document $\mathcal{D}$, $\mathcal{A}=\{\texttt{Retrieve},\texttt{Read},\texttt{Reason}\}$, max depth $d_{\max}$, terminal quota $n_{\mathrm{terminal}}$, $C_{\mathrm{uct}}$, $\eta$}
\KwOut{Selected answer $y^*$}
Build root $s_0=\langle h_0,\mathcal{E}_0,\mathcal{M}_0\rangle$; init $N(s)=N(s,a)=0$, $Q(s,a)=0$\;
All three actions are legal at every nonterminal state (incl.\ $s_0$)\;
$\mathcal{T}\gets [\,]$ \Comment*[r]{path-terminal states in discovery order}
\While{$|\mathcal{T}|<n_{\mathrm{terminal}}$}{
    $s\gets s_0$; $\mathcal{P}\gets [\,]$; $b_{\mathrm{eval}}\gets\mathrm{false}$\;
    \While{$s$ is nonterminal and $\operatorname{depth}(s)<d_{\max}$}{
        \ForEach{$a\in\mathcal{A}$}{
            $\widehat Q(s,a)\gets 0.5$ if $N(s,a)=0$, else $Q(s,a)$\;
            $U(s,a)\gets \widehat Q(s,a)+C_{\mathrm{uct}}\sqrt{\frac{\ln\max\{1,N(s)\}}{\max\{1,N(s,a)\}}}$\;
        }
        $a\gets\arg\max_{a\in\mathcal{A}}U(s,a)$ \Comment*[r]{ties: larger $\pi(a\mid s)$}
        Append $(s,a)$ to $\mathcal{P}$\;
        \eIf{$\operatorname{child}(s,a)$ is undefined}{
            $s'\gets\mathcal{F}(s,a)$; cache $s'$ as child of $(s,a)$\;
            $s\gets s'$; $b_{\mathrm{eval}}\gets(a=\texttt{Reason})$; \textbf{break} \Comment*[r]{expand}
        }{
            $s\gets\operatorname{child}(s,a)$\;
        }
    }
    \While{\textbf{not} $b_{\mathrm{eval}}$ and $s$ has no final answer and $\operatorname{depth}(s)<d_{\max}$}{
        Obtain normalized action probabilities $\pi(\cdot\mid s)$ from policy\;
        Sample $a\sim\operatorname{Categorical}(\pi(\cdot\mid s))$\;
        Append $(s,a)$ to $\mathcal{P}$; $s'\gets\mathcal{F}(s,a)$; cache $s'$ as $\operatorname{child}(s,a)$; $s\gets s'$\;
        \If{$a=\texttt{Reason}$}{
            $b_{\mathrm{eval}}\gets\mathrm{true}$ \Comment*[r]{evaluate immediately}
        }
    }
    $R^o\gets\operatorname{EvidenceVerify}(s)$ if an answer is produced, else $0$\;
    $\mathcal{V}_s\gets\{p:p\text{ is integrated into }\mathcal{M}_s\}$\;
    $R^p\gets |\mathcal{V}_s|^{-1}\sum_{p\in\mathcal{V}_s}\sigma(p,q)$ if $|\mathcal{V}_s|>0$, else $0$\;
    $R\gets\eta R^o+(1-\eta)R^p$\;
    \ForEach{$(u,a)\in\mathcal{P}$}{
        $N(u)\gets N(u)+1$; $N(u,a)\gets N(u,a)+1$\;
        $Q(u,a)\gets Q(u,a)+\bigl(R-Q(u,a)\bigr)/N(u,a)$ \Comment*[r]{undiscounted}
    }
    \If{$s$ has a final answer or $\operatorname{depth}(s)\ge d_{\max}$}{
        Append $(s,R,R^o)$ to $\mathcal{T}$\;
    }
}
\Return{answer from $\arg\max_{(s,R,R^o)\in\mathcal{T}}(R,R^o,-\operatorname{order}(s))$}\;
\end{algorithm}

\noindent\textbf{Planner flow.}
Each iteration follows cached edges from the root using UCT until it expands one previously unseen edge and, unless that edge is already a \texttt{Reason} evaluation boundary, samples a depth-limited continuation with the policy model. The endpoint receives the hybrid reward in Eq.~\eqref{eqaution:reward}, which is backpropagated as a running-mean update along the visited path. Only a state that emits a final answer or exhausts $d_{\max}$ is added to the terminal set $\mathcal{T}$; after $n_{\mathrm{terminal}}$ such trajectories are collected, the planner returns the answer associated with the highest-reward terminal state.

\noindent\textbf{Rollout boundary versus path termination.}
Selecting \texttt{Reason} stops only the current rollout so that the provisional conclusion or next-step intent can be evaluated and backpropagated immediately. Unless that action emits the final-answer marker or reaches $d_{\max}$, its resulting state is not terminal and does not count toward $n_{\mathrm{terminal}}$. Because the transition is cached in the tree, a later UCT iteration may revisit this \texttt{Reason} state and expand any legal child action.

\begin{table}[h]
    \centering
    \small
    \caption{Default planner hyperparameters. These values are fixed across all datasets unless explicitly stated otherwise.}
    \label{tab:default_hyperparams}
    \begin{tabular}{l l}
    \toprule
    \textbf{Component} & \textbf{Default Setting} \\
    \midrule
    UCT exploration constant & $C_{\mathrm{uct}}=\sqrt{2}$ \\
    Max depth & $d_{\max}=6$ \\
    Terminal trajectories & $n_{\mathrm{terminal}}=3$ \\
    Reward mixing & $\eta=0.5$ \\
    Unvisited-edge value prior & $0.5$ \\
    \bottomrule
    \end{tabular}
\end{table}

The default $\eta=0.5$ follows the validation trend in Figure~\ref{fig:additional_ana}(a), where balancing evidence-verification confidence and process relevance yields the best accuracy and remains robust over a broad range of nearby values.

\subsection{Prompt used in \method{}}
\label{apd:prompt}

\smallskip
\noindent\textbf{Entity Split \& Decomposition Prompt (\texttt{Retrieve})}.
The core mechanism of this prompt involves breaking down complex, multi-entity user questions. By utilizing \emph{Reasoning History} to frame the current retrieval intent and \emph{Visual Facts} to discern entity correlations within the document, this mechanism isolates retrieval targets.

\begin{promptbox}{Prompt for Entity Split \& Decomposition }
\textbf{Role}: Your task is to refine the original user question into concise, retrieval-oriented sub-questions.

\textbf{Input}:
- The \textbf{Original User Question}.
- The \textbf{Latest Reasoning} that may contain useful information for refinement.
- \textbf{Visual Fact} that may contain factual information directly extracted from document images, which can be used for entity splitting.

\textbf{Refinement Guidance}:
Follow these steps:

\textbf{Step 1: Entity Identification \& Decomposition}
Identify all key entities (objects, keywords, visual elements, or implicit concepts). Decompose the question if:
\begin{itemize}[leftmargin=*]
  \item Entities are in a parallel relationship.
  \item Entities likely appear in different document locations.
\end{itemize}

\textbf{Step 2: Sub-question Generation \& Validation}
For each entity, generate a sub-question that:
\begin{itemize}[leftmargin=*]
  \item Focuses on a single retrieval target.
  \item Preserves essential constraints (time, scope, conditions).
\end{itemize}

\textbf{Step 3: Reasoning-based Refinement}
Use the latest reasoning to further refine:
\begin{itemize}[leftmargin=*]
  \item Remove sub-questions already answered by the reasoning.
  \item Update sub-questions with new constraints or relationships revealed by reasoning.
\end{itemize}

\textbf{Strict Rules}:
1. Split the question into multiple sub-questions (\textbf{max 3}).
2. Keep rewritten questions concise and optimized for search.
3. If refinement is impossible, use the specified tag.
4. Do \textbf{not} output anything outside the specified tags.

\textbf{Output Format}:

Single question:
\begin{verbatim}
<refined_question>...</refined_question>
\end{verbatim}

Multiple sub-questions:
\begin{verbatim}
<refined_question>
<subparts>
<part id="1">...</part>
<part id="2">...</part>
<part id="3">...</part>
</subparts>
</refined_question>
\end{verbatim}

If refinement is impossible:
\begin{verbatim}
<cannot_refine>...</cannot_refine>
\end{verbatim}
\end{promptbox}

\smallskip
\noindent\textbf{Visual Fact Extraction Prompt (\texttt{Read})}.
The core mechanism of this prompt involves extracting verifiable data from visual elements. Independent of \textbf{Reasoning History}, it solely responses with OCR-extracted text or detailed descriptions of visual elements. The target is to isolate objective factual content from images without the bias of prior reasoning context.
\begin{promptbox}{Prompt For Visual Fact Extraction}
\textbf{Role}: You are a Visual Information Extract Operator in a multi-step decision procedure. You only need to do OCR or provide detailed descriptions.

\textbf{Objective}:
Analyze the provided document pages. Based on the given \textbf{User Question}, do the following:
\begin{itemize}[leftmargin=*]
  \item Extract \textbf{Visual Facts}, including OCR text paragraphs, table contents, or detailed descriptions of figures/charts.
  \item You may first identify relevant regions in the pages, then extract Visual Facts from those regions.
  \item Do \textbf{not} provide the final answer. Only provide extracted Visual Facts.
\end{itemize}

\textbf{Required Output Format}:
Use Markdown format and use \texttt{\#\#\#} to separate the evidence section and the conclusion section. Examples:
\begin{verbatim}
### From Table 1
<OCR of Table 1>

### From Paragraph
<OCR of the paragraph>

### From Figure 2
<detailed description of figure 2>
\end{verbatim}
\end{promptbox}

\smallskip
\noindent\textbf{Visual Conclusion Generation Prompt (\texttt{Read})}.
The core mechanism of this prompt involves generating a visual conclusion based on the intent derived from \textbf{Reasoning History}. It ensures that the output synthesizes high-level semantic information conditioned on current intents.
\begin{promptbox}{Read Action Prompt (Visual Conclusion)}
\textbf{Role}: You are a helpful Visual Assistant.

\textbf{Objective and Rules}:
Analyze the provided document pages. Based on the given \textbf{User Intent}, do the following:
\begin{itemize}[leftmargin=*]
  \item Answer the user intent.
  \item If the current pages do not provide sufficient information, state \texttt{INFORMATION IS INSUFFICIENT} and specify what information is needed.
\end{itemize}

\textbf{Required Output Format}:
Use Markdown format and use \texttt{\#\#\#} to separate the evidence section and the conclusion section. Example:
\begin{verbatim}
### Visual Conclusion
Your visual conclusion here, think step by step.
\end{verbatim}
\end{promptbox}

\smallskip
\noindent\textbf{Update Reasoning History Prompt (\texttt{Reason})}.
The core mechanism of this prompt involves iteratively updating the reasoning history. Drawing inspiration from the reasoning loop in ReAct~\cite{DBLP:conf/iclr/YaoZYDSN023}, this mechanism involves formulating ``search constraints'', defined as a combination of ``Insight'' (derived from current findings) and ``Intent'' (for the next step), to construct and refine the reasoning trajectory through iterative prompting.

\begin{promptbox}{Prompt for Updating Reasoning History}
\textbf{Role}: You are a Step-wise Reasoning Operator in a complex decision tree. Your goal is to solve the user's question by performing iterative reasoning steps.

\textbf{Input}:
- \textbf{Previous Reasoning}: your past thinking steps.
- \textbf{Visual Fact}: newly returned tool output (e.g., visual language model), which contains factual information directly extracted from document images. You can always trust these facts.
- \textbf{Visual Conclusion}: reasoning information produced by the visual language model. You should verify these conclusions carefully based on the Visual Fact, as they may contain errors.

\textbf{Objective}:
Your task setting is multimodal document understanding. The document is visual; you cannot directly see it, but you can obtain information from the tool.
You operate in an iterative loop of \textbf{Insight}, \textbf{Intent}, and \textbf{Memory}.
- Use \textbf{Insight} to describe your thoughts about the question.
- Use \textbf{Intent} to describe what information you want. If you have enough information to answer the question, provide the answer in \textbf{Intent}. Otherwise, request more information by describing your intent to the tool.
- \textbf{Memory} will contain the current Visual Fact and Visual Conclusion.

\textbf{Example}:
\begin{itemize}[leftmargin=*]
  \item \textbf{Question}: What is the population of the capital of Australia?
  \item \textbf{Insight}: I should find out the capital of Australia first, then look up its population.
  \item \textbf{Intent}: \texttt{<requirement> What is the capital of Australia? </requirement>}
\end{itemize}

You will be called again with:
\begin{itemize}[leftmargin=*]
  \item \textbf{Memory}: Australia is a country. The capital is Canberra.
\end{itemize}

You then output:
\begin{itemize}[leftmargin=*]
  \item \textbf{Insight}: The capital of Australia is Canberra. Now I need to find out the population of Canberra.
  \item \textbf{Intent}: \texttt{<requirement> What is the population of Canberra? </requirement>}
\end{itemize}

You will be called again with:
\begin{itemize}[leftmargin=*]
  \item \textbf{Memory}: The population of Canberra is 426,704 as of 2021.
\end{itemize}

You then output:
\begin{itemize}[leftmargin=*]
  \item \textbf{Insight}: The population of Canberra is 426,704 as of 2021. Therefore, the answer is 426,704.
  \item \textbf{Intent}: \texttt{<answer> The population of the capital of Australia is 426,704 as of 2021. </answer>}
\end{itemize}

\textbf{Output Format}:
\begin{itemize}[leftmargin=*]
  \item Your action output \textbf{must} include either \texttt{<requirement>} or \texttt{<answer>} tags.
\end{itemize}
\end{promptbox}

\smallskip
\noindent\textbf{Visual Scoring Prompt}. The core mechanism of this prompt involves constraining the LLM to generate a specific classification token (see \cref{apd:llm_score}). Consequently, we utilize the probability of the predicted token as the final visual relevance score.

\begin{promptbox}{Prompt for Visual Scoring}
\textbf{Task}:
You will receive a question and an image. Review the image and assess whether the image contains useful information for the question.

\textbf{Input}:
\begin{verbatim}
Question: {question}
\end{verbatim}

\textbf{Instruction}:
Please answer with \textbf{A} or \textbf{B}:
\begin{itemize}[leftmargin=*]
  \item \textbf{A}: Yes, the image contains relevant information to the question.
  \item \textbf{B}: No, the image does not contain relevant information.
\end{itemize}

\textbf{Constraint}:
Answer only with the option letter \textbf{A} or \textbf{B}.
\end{promptbox}

\smallskip
\noindent\textbf{Policy Model Prompt}.
The core mechanism of this prompt involves constraining the LLM to generate a specific classification token of action selection (see \cref{apd:llm_score}). Thus we use the probability of each option token as the final selection probability.

\begin{promptbox}{Prompt for Policy Model}

\textbf{Task}:
You will receive a question, a reasoning history to the question, and a unified memory as supplement information. Review and select an action for future process.

\textbf{Input}:
\begin{verbatim}
Question: {question}
Reasoning History: {reasoning_history}
Memory: {memory}
\end{verbatim}

\textbf{Instruction}:
Please answer with \textbf{A} or \textbf{B} or \textbf{C}:
\begin{itemize}[leftmargin=*]
  \item \textbf{A}: Choose \texttt{Retrieve} action. This will refine the query and finding new pages.
  \item \textbf{B}: Choose \texttt{Read} action. This will further anaylise current selected pages.
  \item \textbf{C}: Choose \texttt{Reason} action. This will continue current reasoning history and explore new intents.
\end{itemize}

\textbf{Constraint}:
Answer only with option letter \textbf{A} or \textbf{B} or \textbf{C}.
\end{promptbox}

\smallskip
\noindent\textbf{Evidence Verification Prompt ($R^o$)}.
The visual-evidence field is populated with the contents accumulated in unified memory along the current trajectory (implemented as \texttt{visual\_insights}), while the reasoning field contains the trajectory's current reasoning history.

\begin{promptbox}[coltext=black]{Prompt for Evidence Verification}
\begin{verbatim}
Please evaluate the reasoning process
based on the visual evidence.

Rate how well the reasoning process and :
A: Well Reasoned - The reasoning process
leads to a clear conclusion, and the
conclusion is strongly supported by the
visual evidence.
B: Partially Reasoned - The reasoning contains
some logical elements and partially addresses
the question,
but it may include gaps, minor inaccuracies,
unsupported assumptions, or incomplete analysis.
C: Poorly Reasoned - The reasoning is unclear,
illogical, or largely irrelevant.

Question: {state.question}

Visual Evidence Available:
{memory contents, one insight per line}

Reasoning and Conclusions:
{reasoning_content}

Answer only with the letter (A, B or C).
\end{verbatim}
\end{promptbox}

\subsection{LLM-based Probabilistic Scoring and Action Selection}
\label{apd:llm_score}

Inspired by FRAG~\cite{huang2025frag} and speculative decoding works~\cite{pan2025specreason}, we employ a large language model (LLM) as a lightweight probabilistic scorer. This module serves as the backbone for both visual relevance assessment and the policy's action selection.

\smallskip
\noindent\textbf{Probabilistic Formulation}.
Instead of unconstrained generation, we utilize the LLM as a calibrated classifier by restricting its output vocabulary to a specific set of option tokens, denoted as $\mathcal{O}$.
For a given input context $x$ (e.g., a query-image pair or reasoning history), we enforce the model to output a single token $t \in \mathcal{O}$.
We derive the confidence score $\sigma$ or sampling probability based on the normalized token-level logits:
\begin{equation}
\label{eq:general_score}
P(t \mid x) = \frac{\exp(\ell_t)}{\sum_{t' \in \mathcal{O}} \exp(\ell_{t'})},
\end{equation}
where $\ell_t$ is the logit for token $t$.

\smallskip
\noindent\textbf{Instance 1: Visual Relevance Scoring}.
To assess if a page $p$ contains information relevant to query $q$, we define the option set as $\mathcal{O} = \{\texttt{"A" (Yes)}, \texttt{"B" (No)}\}$. The relevance score is explicitly defined as the probability of the positive class:
\begin{equation}
\label{eq:relevance_score}
\sigma(p, q) \coloneqq P(\texttt{"A"} \mid p, q).
\end{equation}

\smallskip
\noindent\textbf{Instance 2: Action Policy}.
For the policy $\pi(a \mid s)$ defined in \cref{sec:problem}, the option set corresponds to the action space $\mathcal{O} = \{\texttt{"Retrieve"}, \texttt{"Read"}, \texttt{"Reason"}\}$. Here, the probabilities calculated in \cref{eq:general_score} are used as weights to stochastically sample the next action $a_t$. We impose no action-specific prior bias: the three actions have equal priors, and the categorical sampling distribution is therefore the normalized state-specific token probabilities.

\smallskip
\noindent\textbf{Instance 3: Outcome Evidence Verification}.
For the outcome reward, the option set is $\mathcal{O}=\{\texttt{"A"},\texttt{"B"},\texttt{"C"}\}$, mapped to support scores $\{1,0.5,0\}$, respectively. Using the same option-token normalization as \cref{eq:general_score}, we compute the expected support score
\begin{equation}
\label{eq:outcome_reward}
R^o=P(\texttt{"A"}\mid x)+0.5P(\texttt{"B"}\mid x),
\end{equation}
where $x$ contains the question, unified-memory evidence, and reasoning history shown in the prompt above. As specified in Algorithm~\ref{alg:vslp}, $R^o$ is set to $0$ when the trajectory does not produce an answer.

\subsection{Details of VLM Reranking}
\label{apd:vlm_rerank}

Given a retrieved candidate page set $\mathcal{D}_c = \{p_1, \dots, p_n\} \subset \mathcal{D}$, we implement VLM Reranking by directly applying the scoring function $\sigma(p_i, q)$ defined in \cref{eq:relevance_score}.
This provides a relevance score $\sigma_i$ for each page, quantifying the semantic alignment between the visual content and the query.

\smallskip
\noindent\textbf{Adaptive Max-Spectral-Gap Filtering}.
To dynamically isolate the high-confidence evidence set $\mathcal{E}$ from the long tail of irrelevant distractors, we propose an adaptive thresholding strategy.
First, we sort the candidate pages by their scores in descending order: $\sigma_{(1)} \ge \sigma_{(2)} \ge \cdots \ge \sigma_{(n)}$.
We then identify the \emph{decision boundary} by locating the maximum spectral gap between consecutive scores, which signifies the sharpest decline in model confidence:
\begin{equation}
k^* = \operatorname*{arg\,max}_{1 \le i < n} \left( \sigma_{(i)} - \sigma_{(i+1)} \right).
\end{equation}
The filtering threshold is naturally set at the score of the first excluded page, $\sigma_{(k^*+1)}$.
Consequently, only the top-$k^*$ pages are retained for the subsequent \texttt{Read} phase:
\begin{equation}
\mathcal{E} = \{\, p_{(i)} \in \mathcal{D}_c \mid i \le k^* \,\}.
\end{equation}
This ensures that the agent's context window is populated only with information-dense visuals, effectively implementing the "Distractor Pruning" strategy discussed in \cref{ssec:mcts_design}.
This is the implemented filtering rule used throughout the paper; it is not a $k$-means or $2$-means clustering procedure.

\section{More Experimental Details}

\subsection{Details of Baselines and Benchmark Datasets}
\label{ssec:exp_details}

\noindent\textbf{Baselines}.
We compare \method{} against eight baselines, comprising five state-of-the-art MDU frameworks and three diagnostic or reference settings:
\begin{itemize}[leftmargin=*]
\item {\FRAG{}}~\cite{huang2025frag}, which uses an LVLM-based scorer to rank document pages and generates answers from the static top-$k$ selected pages.
\item {\MMM{}}~\cite{cho2024m3docrag}, which performs page-level dense visual retrieval and applies the retrieved visual results for answer generation.
\item {\MDoc{}}~\cite{han2025mdocagent}, which integrates visual and textual retrievers and synthesizes answers via parallel multi-step reasoning pipelines.
\item {\SimpleDoc{}}~\cite{jain2025simpledoc}, which iteratively updates questions and retrieves based on the updated question. Besides, \SimpleDoc{} additionally uses a textual model to refine the retrieval pages based on the pre-generated summaries of each pages.
\item \SLEUTH{}~\cite{liu2026resolving}, a training-free agentic information-extraction pipeline that sequentially extracts and refines page-wise clues within a fixed set returned by one initial retrieval. Our reproduction is reconstructed from the paper's method description and prompts and uses the same visual retriever, page budget, generative backbones, and evaluator as the other baselines.
\item {Direct Generation (Zero-Shot)}, where the backbone model attempts to answer the query directly using its parametric knowledge, serving as a performance lower bound without explicit retrieval mechanisms.
\item {Oracle}, where the backbone model is provided with the ground-truth evidence pages, serving as a performance upper bound to assess the model's reasoning capabilities.
\item \FullDoc{}, a closed-source reference that directly provides the entire PDF to \texttt{Qwen-Long} or \texttt{GPT-5.2} for question answering without explicit retrieval.

\end{itemize}
We taxonomize the retrieval-based baselines into (1) one-shot RAG methods (\FRAG{} and \MMM{}), which retrieve a fixed evidence set before a single generation stage, and (2) iterative RAG methods (\MDoc{}, \SimpleDoc{}, and \SLEUTH{}), which use intermediate outputs to update evidence acquisition or context construction progressively. For \SLEUTH{}, the iteration occurs through sequential multi-agent clue extraction and context refinement within a fixed initially retrieved candidate set, rather than through additional retrieval rounds. \FullDoc{} is reported separately as a non-retrieval, full-document reference.

\smallskip
\noindent\textbf{Reproduction of \SLEUTH{}.}
Because no official code was available, we independently reimplemented \SLEUTH{} from the main paper, its pseudocode, and the four agent prompts released in supplemental Appendix~F. We did not use unpublished preprocessing, serving, or evaluation code; consequently, the reported values are results of our non-official reproduction rather than an official rerun.

Our implementation preserves the published information flow. A frozen late-interaction visual retriever first returns one top-$k$ page set. For every candidate page, Clue Discovery extracts structured textual, numerical, table, chart, and image evidence, while Page Screening independently determines whether its visual content should be retained. All extracted clues, including those from visually filtered pages, remain in the structured evidence memory; only retained page images enter the final visual context. A Difficulty Assessment agent then predicts a binary difficulty label and task-specific instructions, after which the Core Decision stage produces the answer using the corresponding ordinary or reasoning configuration. The system does not issue additional retrieval rounds.

We transcribed the released prompts with only format-level normalization: Clue Discovery and Difficulty Assessment return strict JSON, screening uses fixed fields, and each clue retains its page number and source. If evidence is insufficient, the prescribed output is \texttt{No answers found!}; parsing failures are logged without synthesizing a replacement answer. Although the paper pseudocode mentions region proposals, its released prompts operate on complete pages and no official proposal implementation is specified. We therefore make one whole-page VLM call per candidate page and use the returned \texttt{location} field to record evidence position, without adding a separate region detector.

\begin{table}[h]
    \color{black}
    \centering
    \small
    \caption{Configuration of our non-official \SLEUTH{} reproduction. The substitutions align the baseline with the controlled setup used by the other methods.}
    \label{tab:sleuth_reproduction}
    \resizebox{\linewidth}{!}{
    \begin{tabular}{l l l}
    \toprule
    \textbf{Component} & \textbf{Original default} & \textbf{Our controlled reproduction} \\
    \midrule
    Visual retriever & ColPali-v1.3 & ColQwen-2.5 \\
    Visual backbone & Qwen3VL-8B & GLM-4.6V or Qwen2.5-VL \\
    Initial retrieval size & $k=5$ & $k=9$ unless otherwise specified \\
    Difficulty-conditioned reasoning & Instruct/Thinking route & Qwen3-30B(-A3B-Thinking) \\
    Sampling temperature & 0.1 & 0.1 \\
    \bottomrule
    \end{tabular}}
\end{table}

These substitutions intentionally evaluate \SLEUTH{}'s context-construction strategy under the same retriever, page budget, backbone groups, and evaluator as the other baselines. The comparison should therefore not be interpreted as reproducing the absolute values reported under \SLEUTH{}'s original default configuration.

\smallskip
\noindent\textbf{Datasets and Evaluation Protocols}.
Following established protocols~\cite{jain2025simpledoc}, we evaluate performance on four benchmarks that stress-test long-context MDU capabilities across diverse modalities:
\begin{itemize}[leftmargin=*]
\item {\textsf{MMLongBench}}~\cite{ma2024mmlongbench}: A comprehensive benchmark comprising 1,091 queries over 135 long-form PDFs (Avg. 47.7 pages). It requires complex evidence synthesis across dense text, charts, tables, and layouts.
\item {\textsf{LongDocURL}}~\cite{deng2025longdocurl}: Focuses on extreme context lengths, containing 2,325 queries over 396 documents (Avg. 86.6 pages). This dataset poses severe challenges for long-range evidence localization and aggregation.
\item {\textsf{PaperTab}}~\cite{hui2024uda}: A table-centric question-answering dataset derived from scientific papers, consisting of 393 QA pairs across 307 PDFs (Avg. 11.0 pages).
\item {\textsf{FetaTab}}~\cite{hui2024uda}: Targets open-domain table-based reasoning, comprising 1,023 queries over 878 documents (Avg. 14.9 pages).
\end{itemize}

We employ two rigorous metrics to assess reasoning and retrieval quality.
(1) \textbf{\emph{Answer Quality (Binary Accuracy)}}: We utilize a LLM-based evaluation protocol where \texttt{GPT-5.2} acts as the judge. To reduce sampling variance, the temperature is fixed at 0. The judge evaluates the generated response conditioned on the ground truth, assigning a binary score.
(2) \textbf{\emph{Localization Quality (Hit Rate)}}: We enforce a strict definition of retrieval success. A retrieval instance is considered a ``Hit'' if and only if \emph{all} ground-truth evidence pages are successfully retrieved; otherwise, the score is 0.

\subsection{Details of Ablated Variants}
\label{ssec:ablation_details}

In this section, we provide precise definitions for the model variants evaluated in the ablation study (Section~\ref{sec:exp_ablation} and Table~\ref{tab:ablation_study}). These variants are designed to isolate the contributions of specific modules within the \method{} framework.

\smallskip
\noindent\textbf{Variants on Action Mechanisms}.
These variants test the contribution of the structured designs within our atomic action space.

\begin{itemize}[leftmargin=*]
    \item \textbf{w/o Entity Split \& Decomposition}:
    In this variant, the \texttt{Retrieve} action is stripped of its decomposition logic. Instead of parsing the high-level intent $I_t$ into fine-grained sub-queries $\{q_1, \dots, q_k\}$, the agent uses the raw natural language query $I_t$ directly for vector retrieval. This setting evaluates the system's ability to handle multi-hop retrieval tasks without explicit structural breakdown.

    \item \textbf{w/o Visual Facts}:
    This variant modifies the \texttt{Read} action to bypass the extraction of objective data. The agent is restricted from outputting raw evidence (e.g., specific cell values, OCR snippets, or axis labels) and must rely solely on generating high-level subjective conclusions. This tests whether subjective synthesis alone is sufficient for grounding.

    \item \textbf{w/o Visual Conclusions}:
    Conversely, this variant restricts the \texttt{Read} action to \emph{only} output raw visual facts. The agent is prevented from synthesizing intent-conditioned insights (e.g., ``Trend is increasing''). The downstream \texttt{Reason} module must therefore perform all high-level synthesis directly from the raw data. This tests the cognitive load capacity of the reasoning module.

    \item \textbf{w/o Search Constraints}:
    In this variant, the \texttt{Reason} action does not explicitly formulate structural search constraints (e.g., ``Target: Table, Year: 2023''). Instead, it passes the implicit hidden state $h_t$ directly to the retrieval module. This setting evaluates the contribution of explicit structural query reformulation to targeted retrieval.
\end{itemize}

\smallskip
\noindent\textbf{Variants on Trajectory Planning Strategy}.
These variants assess the contribution of the search-based inference engine compared to standard linear or greedy approaches.

\begin{itemize}[leftmargin=*]
    \item \textbf{w/o Visual-Semantic Lookahead Planning}:
    This variant removes the tree search mechanism entirely. The agent operates in a standard ``Greedy Agent'' mode, where at each step $t$, it selects the action with the highest immediate probability from the policy model: $a_t = \arg\max_{a} \pi(a \mid s_t)$. This serves as a baseline to quantify the value of lookahead optimization versus linear execution.

    \item \textbf{w/o Early Termination Rollout}:
    This variant alters the simulation phase of the MCTS. Instead of our \textbf{Early Termination} strategy (which halts simulation immediately upon answer generation to inspect evidence quality), this variant allows the rollout to continue until the model autonomously decides to terminate (generating a final answer token). The value $V(s)$ is then derived solely from the model's self-confidence in the final answer. This tests whether separating ``evidence quality'' from ``generative confidence'' is necessary for robust planning.
\end{itemize}

\subsection{Extended Analyses on Parameter Sensitivity and Computational Efficiency}
\label{ssec:extended_analysis}

In this section, we provide a deeper investigation into the hyperparameter sensitivity, retrieval robustness, and computational efficiency of \method{}.

\subsubsection{Detailed Analysis of Retrieval Budget Sensitivity}
\label{sssec:retrieval_budget}

We provide a granular breakdown of the sensitivity analysis presented in Figure~\ref{fig:qa_acc_topk}, evaluating system performance across end-to-end accuracy, evidence coverage (Hit Rate), and computational efficiency (Used Page Num). To rigorously assess the trade-off between recall and noise, we track \textbf{Hit Rate} (the percentage of queries where retrieved context contains all ground-truth pages) and \textbf{Used Page Num} (the average number of unique visual pages processed).

\smallskip
\noindent\textbf{Retrieval-Budget Behavior}.
The ``Accuracy vs. $k$'' plot (Figure~\ref{fig:qa_acc_topk}(a)) highlights a fundamental divergence.
{Baselines like \MMM{} and \FRAG{}} effectively cap their performance at $k=9$. Increasing the budget to $k=12$ yields diminishing returns or degradation, indicating a failure to manage the {Precision-Recall Trade-off}: while higher $k$ improves recall (Hit Rate increases by $\approx 2.6\%$), it introduces disproportionate noise (``distractor flooding''), confusing the reasoning module.
In contrast, {\method{}} maintains a monotonic increase over the tested range, peaking at \textbf{63.24\%} at $k=12$. By decoupling \emph{Retrieval} from \emph{Reading} (via Value Function $V(s)$), \method{} filters candidate evidence before reading, which may help use the expanded search space while limiting information overload.

\smallskip
\noindent\textbf{Efficiency vs. Brute Force}.
Comparing ``Hit Rate'' (Figure~\ref{fig:qa_acc_topk}(b)) and ``Used Page Num'' (Figure~\ref{fig:qa_acc_topk}(c)) reveals our efficiency.
\textbf{\emph{Brute Force (\FRAG{})}} creates a linear relationship between budget and usage, maximizing recall at $k=12$ but forcing the model to digest maximum noise.
\textbf{\emph{Aggressive Filtering (\SimpleDoc{})}} maintains low usage ($\approx 2$ pages) but suffers from instability, with Hit Rate fluctuating between $k=9$ and $12$, suggesting rigid criteria fail on long-tail evidence.
\textbf{\method{}} offers a favorable balance in this setting. At $k=12$, it obtains similar recall while processing $\approx 25\%$ fewer pages (\textbf{9.07} vs. 12.00), suggesting that Entity Split \& Decomposition and adaptive filtering reduce some redundant evidence.

\subsubsection{Shared-Visual-Retriever Controlled Comparison}
\label{sssec:shared_retriever}

The main comparison retains each baseline's published retrieval design: in particular, \MDoc{} combines the \texttt{ColQwen-2.5} visual retriever with an additional \texttt{ColBERTv2} textual retriever. To isolate the potential effect of this extra retrieval channel, we construct \textbf{\MDoc{}-Visual}, a controlled variant in which the \texttt{ColBERTv2} channel is removed and all document retrieval is performed by the same frozen \texttt{ColQwen-2.5} visual retriever used by \MMM{}, \SimpleDoc{}, \SLEUTH{}, and \method{}. The remaining agent, generation, and evaluation settings follow the original comparison. All controlled methods use the same page index and a unified budget of at most $k=9$ unique pages.
\smallskip
\noindent\textbf{Hit-rate accounting for the original \MDoc{}.}
\MDoc{} first applies OCR to the document and divides the recognized text into chunks for its textual retrieval channel, whereas both benchmarks with localization annotations provide evidence labels only at page level. A textual chunk hit therefore cannot be evaluated at its native granularity against the available gold annotations. Mapping every retrieved chunk back to its source page would instead form a heterogeneous page-level union that is not directly comparable with methods that retrieve page images. To preserve a common page-level evaluation unit, the Hit Rate reported for the original \MDoc{} is computed from its visual-retrieval branch only; textual-retrieval hits are excluded. Its Accuracy nevertheless uses the complete original hybrid system, including both visual and textual branches. Consequently, the reported Hit Rate characterizes visual evidence localization and may conservatively understate the coverage of the full hybrid retriever. For \MDoc{}-Visual, this distinction disappears, so its Hit Rate is directly comparable with the other visual-only methods.

\begin{table*}[t]
    \color{black}
    \centering
    \small
    \caption{Shared-visual-retriever controlled comparison with the \texttt{GLM-4.6V} backbone. The original \MDoc{} result is included as an original-protocol reference: its Accuracy uses the complete visual--textual system, while its Hit Rate covers only the page-level visual-retrieval branch. All rows below the separator use only the same frozen \texttt{ColQwen-2.5} visual retriever and a maximum of $k=9$ unique pages. We report Accuracy (\textbf{Acc.}, unit: \%) and strict Retrieval Hit Rate (\textbf{Hit}, unit: \%); Hit Rate is unavailable for \textsf{PaperTab} and \textsf{FetaTab}.}
    \label{tab:shared_retriever}
    \setlength{\tabcolsep}{4.5pt}
    \renewcommand{\arraystretch}{1.05}
    \resizebox{0.85\textwidth}{!}{
    \begin{tabular}{l l r r r r r r r}
    \toprule
    \multirow{2}{*}{\textbf{Method}} &
    \multirow{2}{*}{\textbf{Retriever Setup}} &
    \multicolumn{2}{c}{\textbf{\textsf{MMLongBench}}} &
    \multicolumn{2}{c}{\textbf{\textsf{LongDocURL}}} &
    \textbf{\textsf{PaperTab}} &
    \textbf{\textsf{FetaTab}} &
    \textbf{Avg.} \\
    \cmidrule(lr){3-4} \cmidrule(lr){5-6} \cmidrule(lr){7-7}
    \cmidrule(lr){8-8} \cmidrule(lr){9-9}
    & & \textbf{Acc.} & \textbf{Hit} & \textbf{Acc.} & \textbf{Hit}
      & \textbf{Acc.} & \textbf{Acc.} & \textbf{Acc.} \\
    \midrule
    \multicolumn{9}{l}{\emph{Original-protocol reference}} \\
    \MDoc{} (Original) & Visual + text
      & 56.19 & 75.74 & 62.06 & 72.79 & 52.93 & 70.18 & 60.34 \\
    \midrule
    \multicolumn{9}{l}{\emph{Shared-visual-retriever setting}} \\
    \MDoc{}-Visual & Visual only
       & 56.92 & 75.74 & 64.17 & 72.79
      & 43.77 & 70.47 & 58.83 \\
    \MMM{} & Visual only
      & 57.84 & 75.74 & 65.42 & 72.79 & 42.98 & 71.35 & 59.40 \\
    \SimpleDoc{} & Visual only
      & 56.65 & 61.89 & 63.44 & 59.01 & 47.07 & 69.78 & 59.24 \\
    \SLEUTH{} & Visual only
      & 55.09 & 75.74 & 62.84 & 72.79 & 43.00 & 71.06 & 58.00 \\
    \rowcolor{oursbg!30}
    \method{} (Ours) & Visual only
      & 63.06 & 78.58 & 68.77 & 74.34 & 55.97 & 77.26 & 66.27 \\
    \bottomrule
    \end{tabular}}
\end{table*}

Removing the textual retrieval channel changes \MDoc{}'s average accuracy from 60.34\% to 58.83\% ($-1.51$ points), with dataset-dependent effects: the visual-only variant improves on \textsf{MMLongBench}, \textsf{LongDocURL}, and \textsf{FetaTab}, but declines on \textsf{PaperTab}. The identical Hit Rates of the two \MDoc{} variants are expected because, as described above, this metric covers their shared visual-retrieval branch only. Under the strictly shared visual retriever, \method{} achieves 66.27\% average accuracy, exceeding \MDoc{}-Visual by 7.44 points and remaining best on all four datasets. This result reduces the retrieval-module confound, although the systems continue to differ in reasoning architecture and inference cost.

\subsubsection{Impact of Reward Balancing Factor ($\eta$)}
\label{sssec:reward_balancing}

The hyperparameter $\eta$ controls the trade-off between evidence-verification confidence ($R^o$) and page relevance ($R^p$) in our hybrid value function: $V(s) = \eta \cdot R^o + (1-\eta) \cdot R^p$. As shown in Figure~\ref{fig:additional_ana}(a), the performance trajectory supports three observations within the tested range.

\smallskip
\noindent\textbf{Complementarity of Hybrid Signals}.
The peak at $\eta=0.5$ suggests that combining the two signals is beneficial in this experiment. Outcome reward represents answer confidence, while process reward supplies evidence-relevance feedback during search.

\smallskip
\noindent\textbf{Outcome-Only Reward}.
Setting $\eta=1.0$ removes the process-relevance term. The drop to 61.93\% is consistent with the process signal helping distinguish between promising but incomplete paths and low-relevance paths in this setting.

\smallskip
\noindent\textbf{Sensitivity Range}.
The system maintains accuracy above 62\% across $\eta \in [0.25, 0.75]$, indicating limited variation over this tested interval.

\subsubsection{Cost-Benefit Analysis and Optimization}
\label{sssec:cost_benefit}

Figure~\ref{fig:additional_ana}(b) presents a comparative analysis of token consumption versus accuracy.

\smallskip
\noindent\textbf{Accuracy--Token Trade-off}.
A major critique of agentic systems is efficiency, and we report token use together with accuracy.
Baselines such as \FRAG{} and \MDoc{} consume $6.4\times$ and $3.2\times$ more tokens than static \MMM{}, while changing average accuracy by $+0.27\%$ and $-1.92\%$, respectively.
\method{} also incurs substantial token cost, but obtains the best average accuracy in the tested setting. The following budget-aligned comparison examines whether the gain can be explained by token volume alone.

\smallskip
\noindent\textbf{Potential Optimization via KV Caching}.
The primary cost driver is VLM-based reranking. This component may benefit from caching because (1) the context is dominated by image tokens ($\approx 20:1$ visual-to-text ratio), and (2) candidate page images remain fixed while textual sub-queries change.
Reusing cached visual representations could reduce repeated encoding cost, but this optimization is not implemented or measured in the current evaluation.

\subsubsection{Practical Resource Profile}
\label{sssec:practical_resources}

We report accuracy, average token use, and allocated GPU memory on \textsf{MMLongBench} and \textsf{LongDocURL}. All LLMs are served with \texttt{vllm serve}; each LLM instance uses two NVIDIA A100 GPUs with approximately 110\,GB allocated. The serving configuration, and hence the allocated memory total for a given method, is unchanged across the two datasets. The allocations describe provisioned memory rather than measured per-item peaks. \FRAG{} uses the VLM only; \MMM{} uses the VLM and visual retriever; \MDoc{} uses the LLM, VLM, and visual/text retrievers; and \SimpleDoc{}, \SLEUTH{}, and \method{} use the LLM, VLM, and visual retriever.

\begin{table}[h]
    \color{black}
    \centering
    \small
    \caption{Accuracy, average token consumption, and allocated model-serving GPU memory on \textsf{MMLongBench} and \textsf{LongDocURL}. Memory totals are shared across datasets.}
    \label{tab:practical_resources}
    \setlength{\tabcolsep}{3pt}
    \resizebox{\linewidth}{!}{
    \begin{tabular}{l r r r r r}
    \toprule
    \multirow{2}{*}{\textbf{Method}} & \multicolumn{2}{c}{\textbf{\textsf{MMLongBench}}} & \multicolumn{2}{c}{\textbf{\textsf{LongDocURL}}} & \multirow{2}{*}{\textbf{GPU Mem. (GB)}} \\
    \cmidrule(lr){2-3} \cmidrule(lr){4-5}
    & \textbf{Acc. (\%)} & \textbf{Tokens (k)} & \textbf{Acc. (\%)} & \textbf{Tokens (k)} & \\
    \midrule
    \FRAG{} & 58.11 & 256.2 & 64.73 & 440.2 & 111 \\
    \MMM{} & 57.84 & 40.6 & 65.42 & 41.5 & 120 \\
    \MDoc{} & 56.19 & 129.2 & 62.06 & 129.1 & 237 \\
    \SimpleDoc{} & 56.65 & 22.9 & 63.44 & 24.7 & 232 \\
    \SLEUTH{} & 55.09 & 107.9 & 62.84 & 110.2 & 232 \\
    \method{} & \textbf{63.06} & 308.0 & \textbf{68.77} & 301.6 & 232 \\
    \bottomrule
    \end{tabular}}
\end{table}

\method{} achieves the highest accuracy on both datasets but is not the least expensive method: it uses substantially more tokens and allocated model-serving memory than the lightest baselines. Its token use is higher than \FRAG{} on \textsf{MMLongBench} but lower on \textsf{LongDocURL}, while its memory allocation is similar to \SimpleDoc{}. We therefore interpret the result as an explicit, dataset-dependent accuracy--resource trade-off rather than a claim of uniformly lower deployment cost.

\subsubsection{Measured Runtime on MMLongBench and LongDocURL}
\label{sssec:measured_runtime}

We report mean wall-clock time per question under each method's serving configuration on \textsf{MMLongBench} and \textsf{LongDocURL} in \cref{tab:measured_runtime}.

\begin{table}[h]
    \color{black}
    \centering
    \small
    \caption{Mean end-to-end runtime per question on \textsf{MMLongBench} and \textsf{LongDocURL}.}
    \label{tab:measured_runtime}
    \begin{tabular}{l r r}
    \toprule
    \multirow{2}{*}{\textbf{Method}} & \multicolumn{2}{c}{\textbf{Mean Runtime (s/question)}} \\
    \cmidrule(lr){2-3}
    & \textbf{\textsf{MMLongBench}} & \textbf{\textsf{LongDocURL}} \\
    \midrule
    \FRAG{} & 86.5 & 143.3 \\
    \MMM{} & 20.1 & 21.2 \\
    \MDoc{} & 52.9 & 52.0 \\
    \SimpleDoc{} & 63.2 & 67.5 \\
    \SLEUTH{} & 38.4 & 38.8 \\
    \method{} & 179.3 & 172.5 \\
    \bottomrule
    \end{tabular}
\end{table}

\subsubsection{Three-Run Budget-Aligned Evaluation}
\label{sssec:compute_matched}

To compare against baselines under an aligned candidate budget, we run each linear baseline three times independently and select the final response using \texttt{Qwen3-30B(-A3B-Thinking)} (the same textual LLM backbone). Given only the question and the three candidate answers, the selector chooses the best candidate index without access to ground-truth answers or external references. This matches the three terminal trajectories explored by \method{}, while all selector tokens are included in the reported totals.

\begin{promptbox}[coltext=black]{Prompt for Three-Run Answer Selection}
\begin{verbatim}
Question:
{question}

Candidates:
0) {answers[0]}
1) {answers[1]}
2) {answers[2]}

Task: choose the single best candidate answer
for this question. Use only question-answer
relevance, specificity, and internal
consistency. Do not use any ground-truth or
external references. If multiple are
equivalent, prefer shorter and cleaner
wording. Return JSON only:
{"selected_index": 0 or 1 or 2}.
\end{verbatim}
\end{promptbox}

\begin{table}[h]
    \color{black}
    \centering
    \small
    \caption{Three-run budget-aligned comparison on \textsf{MMLongBench}. The protocol aligns candidate count rather than exact token consumption.}
    \label{tab:compute_matched}
    \begin{tabular}{l l r r}
    \toprule
    \textbf{Method} & \textbf{Setting} & \textbf{Acc.} & \textbf{Avg Tokens (k)} \\
    \midrule
    \FRAG{} & 3 runs + LLM selector & 59.12 & 331.8 \\
    \MMM{} & 3 runs + LLM selector & 58.48 & 128.1 \\
    \MDoc{} & 3 runs + LLM selector & 55.91 & 382.7 \\
    \SimpleDoc{} & 3 runs + LLM selector & 57.10 & 91.9 \\
    \SLEUTH{} & 3 runs + LLM selector & 56.74 & 350.7 \\
    \method{} & 1 planner run (3 terminals) & \textbf{63.06} & 308.0 \\
    \bottomrule
    \end{tabular}
\end{table}

\method{} achieves 63.06\% with a single planner run (308k tokens), whereas the three-run \FRAG{} configuration with an LLM selector reaches 59.12\% using 331k tokens, suggesting \method{}'s search-based trajectory selection is more compute-efficient than independent reranking.
In particular, \FRAG{} and \MDoc{} consume comparable or larger token totals, suggesting that the gain is not explained by token volume alone. Because token counts are not identical for every method, this experiment should be interpreted as candidate-count alignment rather than exact compute matching.

\subsubsection{Repeated-Run Stability}
\label{sssec:repeated_runs}

Because \method{} contains stochastic LLM calls and sampled rollouts, we perform three independent runs under the same fixed default protocol.

\begin{table}[h]
    \color{black}
    \centering
    \small
    \caption{Repeated-run stability of \method{} with \texttt{GLM-4.6V}. We use the fixed default planner setting across datasets.}
    \label{tab:repeated_runs}
    \begin{tabular}{l r r r c}
    \toprule
    \textbf{Dataset} & \textbf{Run-1} & \textbf{Run-2} & \textbf{Run-3} & \textbf{Mean $\pm$ Std} \\
    \midrule
    MMLongBench & 63.06 & 63.61 & 61.59 & $62.75 \pm 1.04$ \\
    LongDocURL & 68.77 & 66.84 & 69.08 & $68.23 \pm 1.21$ \\
    PaperTab & 55.97 & 52.67 & 53.69 & $54.11 \pm 1.69$ \\
    FetaTab & 77.26 & 75.86 & 75.29 & $76.14 \pm 1.01$ \\
    \bottomrule
    \end{tabular}
\end{table}

Table~\ref{tab:repeated_runs} provides a descriptive estimate of run-to-run variability from three independent runs. The largest reported standard deviation across the four datasets is 1.69 percentage points. Because only three runs are available, we treat these results as setting-specific stability evidence rather than a broad statistical guarantee.

\subsubsection{Hybrid Reward Reliability}
\label{sssec:reward_reliability}

To directly evaluate the effectiveness of our hybrid reward as a trajectory-selection signal on \textsf{MMLongBench}, we measure selection accuracy over the terminal candidate trajectories explored by \method{}. Because 34.37\% of all questions contain no correct trajectory among the explored candidates (where any selector must fail), we report selection accuracy on two diagnostic subsets: (i) questions with \emph{at least one correct} candidate trajectory, and (ii) \emph{mixed correct/incorrect} candidate sets containing both correct and incorrect trajectories, where the selector directly determines final correctness. We compare \method{}'s hybrid-reward selection against random selection and LLM-based candidate selection.

\begin{table}[h]
    \color{black}
    \centering
    \small
    \caption{Trajectory-selection accuracy (\%) on \textsf{MMLongBench} for candidate sets with at least one correct trajectory and mixed correct/incorrect candidate sets.}
    \label{tab:reward_reliability}
    \resizebox{\linewidth}{!}{
    \begin{tabular}{l r r}
    \toprule
    \textbf{Strategy} & \textbf{At least one correct (\%)} & \textbf{Mixed correct/incorrect (\%)} \\
    \midrule
    Random select & 84.98 & 55.34 \\
    LLM select & 94.41 & 81.40 \\
    Hybrid-reward (\method{}) & \textbf{96.09} & \textbf{86.98} \\
    \bottomrule
    \end{tabular}}
\end{table}

As shown in Table~\ref{tab:reward_reliability}, hybrid-reward selection achieves 96.09\% accuracy when at least one correct trajectory is present and 86.98\% on mixed-correctness candidate sets, outperforming random selection and LLM selection by \textbf{31.64} and \textbf{5.58} percentage points on mixed candidate sets, respectively. These results demonstrate the effectiveness of our hybrid reward signal for trajectory selection.

\subsubsection{Judge Robustness}
\label{sssec:judge_robustness}

To reduce dependence on a single evaluator, we reuse the original \texttt{GPT-5.2} binary labels from the main evaluation and re-evaluate the same saved method outputs with \texttt{Qwen-Max}; both judges use temperature 0. We use the following prompt without dataset-specific matching rules:

\begin{promptbox}[coltext=black]{Prompt for Answer Evaluation}
\begin{verbatim}
The target question:
{question}
The ground truth answer:
{gold_answer}
The model response:
{pred_answer}
Please extract the final answer from the model
response and assign a binary score (0 or 1)
based on the ground truth answer.
\end{verbatim}
\end{promptbox}

The evaluator is therefore responsible for extracting the final answer and resolving aliases, formatting, and partial responses under this general instruction. The cross-judge experiment tests whether the evaluation conclusion is stable when the judge model changes.

\begin{table}[h]
    \color{black}
    \centering
    \small
    \caption{Cross-judge robustness on \textsf{MMLongBench}. $\Delta$ denotes Qwen-Max minus GPT-5.2 accuracy.}
    \label{tab:cross_judge}
    \resizebox{\linewidth}{!}{
    \begin{tabular}{l r r r r}
    \toprule
    \textbf{Method} & \textbf{GPT-5.2 Acc.} & \textbf{Qwen-Max Acc.} & \textbf{$\Delta$} & \textbf{Cohen's $\kappa$} \\
    \midrule
    \FRAG{} & 0.5811 & 0.5600 & -0.0211 & 0.9353 \\
    \MMM{} & 0.5784 & 0.5848 & +0.0064 & 0.9654 \\
    \MDoc{} & 0.5619 & 0.5451 & -0.0165 & 0.9289 \\
    \SimpleDoc{} & 0.5665 & 0.5527 & -0.0138 & 0.9343 \\
    \SLEUTH{} & 0.5509 & 0.5472 & -0.0037 & 0.9706 \\
    \method{} & 0.6306 & 0.5976 & -0.0330 & 0.9073 \\
    \bottomrule
    \end{tabular}}
\end{table}

The score shifts are modest across methods, and Cohen's $\kappa$ remains above 0.90, indicating high inter-judge agreement. The relative ordering is also stable, supporting the robustness of the evaluation conclusion.

\subsubsection{Failure-Mode Validation}
\label{sssec:failure_mode_validation}

We define a full-dataset audit over all 1,091 \textsf{MMLongBench} questions using \MMM{} as the naive visual-RAG reference system. The 244 questions whose gold answer is \emph{Not answerable} remain part of the benchmark evaluation but are ineligible for I1--I3 annotation, leaving 847 answerable candidates. For each candidate, the gold \texttt{evidence\_pages} and \texttt{evidence\_sources} metadata are used for deterministic routing, after which the case is reviewed by a human annotator. Labels are non-exclusive, and cases involving unresolved metadata issues or annotation uncertainty are retained as uncertain rather than being forced into a failure category.

\begin{itemize}[leftmargin=*]
    \color{black}
    \item \textbf{I1: Distractor Flooding} is retrieval-side. For a single-hop question, I1 is assigned when the retrieved pages have no overlap with the gold evidence pages. For a multi-hop question, complete evidence miss is I1; partial or full evidence coverage is assigned I1 only when a concrete retrieved distractor can be identified as misleading the answer process.
    \item \textbf{I2: Scattered Information} is restricted to confirmed multi-hop questions. It is assigned when the finite retrieval/context window covers or preserves only part of the complementary evidence chain, or when the system fails to combine the required multi-page steps despite retrieving them.
    \item \textbf{I3: Alignment Gap} is generation-side and requires all three conditions: \MMM{} answers incorrectly; the query is multi-source according to \texttt{evidence\_sources}; and at least one retrieved page overlaps \texttt{evidence\_pages}, but the generated answer misuses or incorrectly combines cross-modal information on the overlapping page(s). I3 may co-occur with I1 or I2.
\end{itemize}

After the I1--I3 labels are frozen without access to \method{} outputs, we join \method{}'s predictions on the same questions. For each label, an unresolved failure is counted when \method{} still answers the question incorrectly; reduction is computed relative to the tagged \MMM{} failures. The overall row counts unique questions rather than labels.
\begin{table}[h]
    \color{black}
    \centering
    \small
    \caption{Full-dataset failure-mode audit on answerable \textsf{MMLongBench} questions. I1--I3 are multi-label; \emph{Not answerable} and unresolved labels are excluded from mode-specific denominators.}
    \label{tab:failure_modes}
    \resizebox{\linewidth}{!}{
    \begin{tabular}{l r r r}
    \toprule
    \textbf{Failure Mode} & \textbf{Tagged M3DocRAG Failures} & \textbf{ATOM Failures} & \textbf{Reduction} \\
    \midrule
    I1: Distractor Flooding & 115 & 98 & 14.8\% \\
    I2: Scattered Information & 143 & 119 & 16.8\% \\
    I3: Alignment Gap & 59 & 46 & 22.0\% \\
    \midrule
    Any attributed failure & 263 & 216 & 17.9\% \\
    \bottomrule
    \end{tabular}}
\end{table}

\method{} recovers 14.8--22.0\% of the three attributed subsets. This descriptive audit uses overlapping labels and one human verifier; it does not support component-level causal attribution or inter-annotator agreement estimates.

\begin{figure*}[t]
    \centering
    \includegraphics[width=0.85\textwidth]{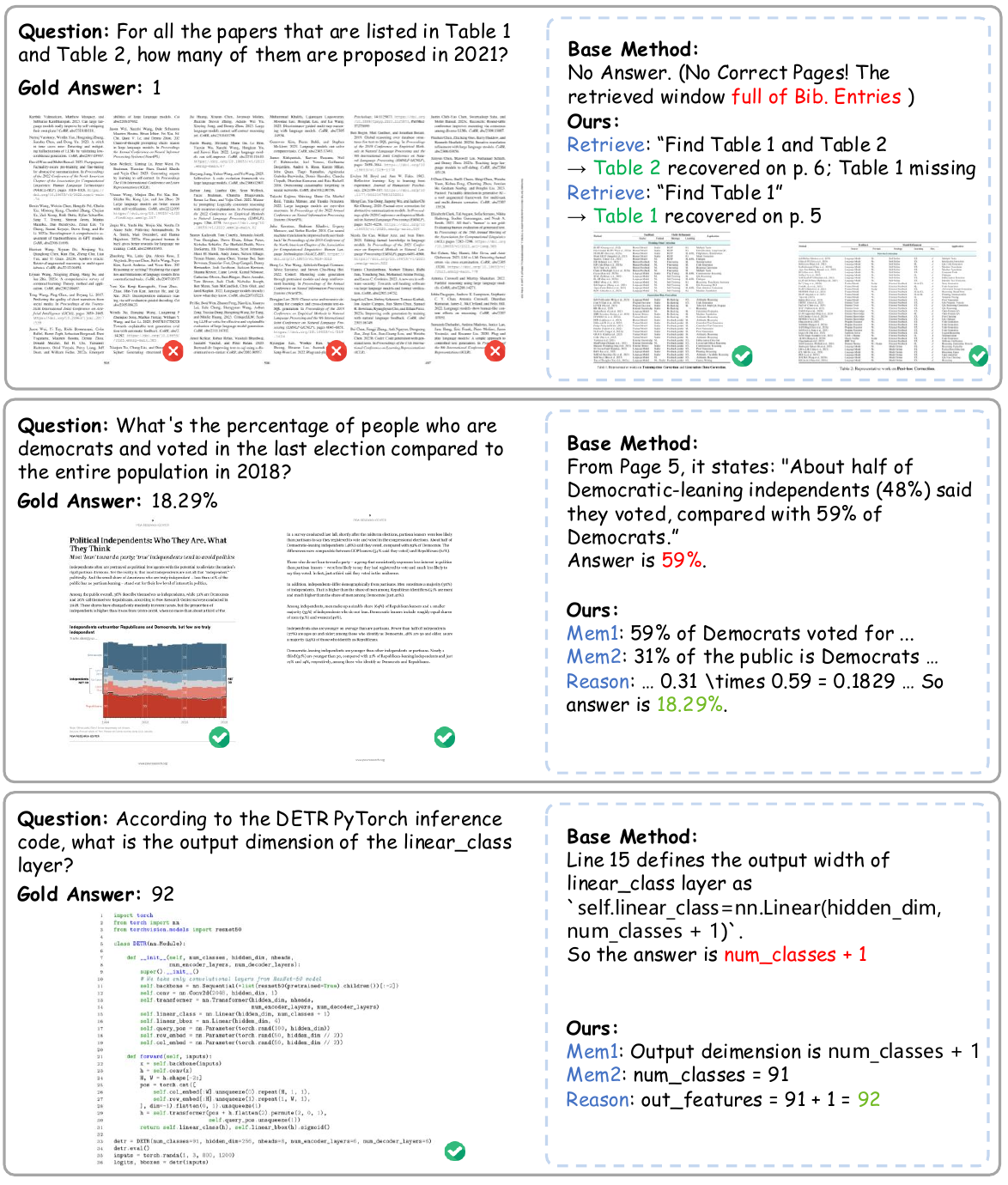}
    \Description{Representative examples from the failure-mode audit (top to bottom: I1--I3).}
    \caption{Representative examples from the failure-mode audit (top to bottom: I1--I3).}
    \label{fig:failure_case_study}
\end{figure*}

Figure~\ref{fig:failure_case_study} illustrates one representative example for each failure mode, contrasting how \MMM{} fails with how \method{} recovers the required evidence and produces the correct answer.

\noindent\textbf{I1: Distractor Flooding (top).}
The query asks how many papers listed in Tables~1 and~2 were proposed in 2021. Because bibliography pages contain dense ``2021'' matches, they crowd out \MMM{}'s retrieval window so that neither target page (pp.~5--6) is retrieved, causing the baseline to fail on the question. In contrast, \method{} detects that the target tables are missing and issues progressively refined sub-queries that recover Table~2 (p.~6) and then Table~1 (p.~5), allowing it to inspect both tables and identify the single 2021 entry (1).

\noindent\textbf{I2: Scattered Information (middle).}
Answering the query requires combining two facts spread across separate pages: p.~3 states that Democrats make up 31\% of the population, while p.~5 reports a 59\% voting rate among Democrats. Even though both pages are retrieved, \MMM{} fails to synthesize the two cross-page facts into the joint percentage. \method{} preserves both facts in Unified Memory and combines them in a subsequent \texttt{Reason} step ($0.31\times0.59=18.29\%$), matching the ground-truth answer.

\noindent\textbf{I3: Alignment Gap (bottom).}
Although \MMM{} ranks the sole relevant page first, it stops at the local layer definition and outputs the symbolic expression \texttt{num\_classes + 1} without substituting the parameter value instantiated elsewhere on the same page (\texttt{num\_classes=91}). By retaining both the constructor argument and the layer definition in memory, \method{} binds the variable across the code snippet and evaluates the final dimension as $91+1=92$.

\end{document}